\documentclass[letterpaper]{article} 
\usepackage{aaai2027} 
\usepackage[hyphens]{url} 
\usepackage{graphicx} 
\usepackage{natbib} 
\usepackage{caption} 
\usepackage{algorithm}
\usepackage{algorithmic}
\usepackage{enumerate}
\usepackage{amssymb}
\usepackage{amsmath}
\usepackage{amsfonts}

\usepackage{multirow}
\usepackage{makecell}
\usepackage{booktabs}
\usepackage{tabularx}
\newcolumntype{C}[1]{>{\centering\arraybackslash}m{#1}}

\usepackage{newfloat}
\usepackage{listings}
\DeclareCaptionStyle{ruled}{labelfont=normalfont,labelsep=colon,strut=off} 
\floatstyle{ruled}
\newfloat{listing}{tb}{lst}{}
\floatname{listing}{Listing}

\title{Graph-grounded LLM Agent for Self-evolving Analog Testbench Generation}

\author{
    Jiayi Tu\textsuperscript{\rm 1}, 
    Jindong Tu\textsuperscript{\rm 2}, 
    Baofu Han\textsuperscript{\rm 1,3}\corresponding, 
    Meng Zhang\textsuperscript{\rm 1}\corresponding, 
    Guoqing Li\textsuperscript{\rm 1,4}, \\
    Zushuai Xie\textsuperscript{\rm 5}, 
    Tinghuan Chen\textsuperscript{\rm 2}\corresponding
}

\affiliations{
    \textsuperscript{\rm 1}Southeast University \\
    \textsuperscript{\rm 2}The Chinese University of Hong Kong, Shenzhen \\
    \textsuperscript{\rm 3}Singapore University of Technology and Design \\
    \textsuperscript{\rm 4}Shandong Yunhai Guochuang Innovative Technology Co., Ltd. \\
    \textsuperscript{\rm 5}Nanjing University of Posts and Telecommunications \\
}

\begin{document}

\maketitle

\begin{abstract}
Automated analog testbench generation remains a critical bottleneck in circuit verification, as existing approaches struggle to reconcile generation flexibility with verification completeness. We propose a graph-grounded large language model agent for self-evolving analog testbench generation. The framework constructs a hierarchical graph representation that integrates circuit structure and verification semantics, and formulates testbench generation as a finite-horizon Markov decision process to preserve verified progress during simulator-guided revisions. It further accumulates verification experience and transfers compatible decision priors across circuits, enabling continuous improvement without parameter updates. Experiments with six historical circuits and 32 distinct test circuits across three large language model backends demonstrate an average verified key performance indicator coverage of 76.42\% within a budget of five model calls, outperforming the strongest independent baseline by 42.69 percentage points. With ten model calls, experience accumulation further increases coverage from 78.25\% to 86.43\%.
\end{abstract}

\section{Introduction}
Analog circuit verification determines whether a design satisfies its functional and performance specifications. A testbench (TB) translates verification requirements into executable simulations by specifying device-under-test (DUT) instantiation, sources, loading conditions, analyses, and key performance indicator (KPI) measurements~\cite{chang2007verification,chen2025analogtester}. Successful simulation alone does not establish correct verification, as a TB may exercise unintended operating conditions, measure incorrect quantities, or leave required KPIs uncovered. Reliable TB construction requires circuit-specific reasoning that connects circuit topology and interface roles to simulation configurations and measurement objectives. These tightly coupled decisions require repeated circuit inspection, simulation, and revision, making TB construction a major bottleneck in analog circuit verification~\cite{han2025repeated,han2025pbfl}.

\begin{figure}[t]
    \centering
    \includegraphics[width=\linewidth]{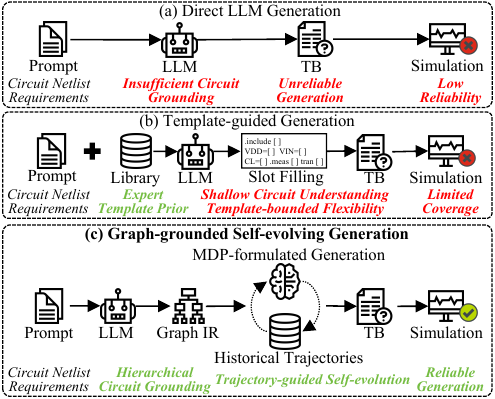}
    \caption{Motivation for graph-grounded analog TB generation. (a) Direct generation. (b) Template-guided generation. (c) The proposed graph-grounded generation framework.}
    \label{fig1}
\end{figure}

Large language models (LLMs) have demonstrated considerable potential in hardware generation and verification~\cite{liu2023verilogeval,lu2024rtllm,qiu2024autobench}, analog circuit design~\cite{lai2025analogcoder}, and simulator-guided code refinement~\cite{blocklove2025edafeedback,qiu2025correctbench}. Fig.~\ref{fig1}(a) illustrates direct TB generation from DUT netlists and verification requirements. Although netlists explicitly describe device connectivity and subcircuit boundaries, functional roles, interface semantics, and verification relationships remain implicit. Direct generation couples circuit interpretation with TB construction, making it difficult to maintain consistency across interface connections, simulation configurations, and KPI measurements.

Template-guided generation improves reliability through expert-designed TB skeletons, as illustrated in Fig.~\ref{fig1}(b)~\cite{chen2025analogtester}. Its generation space is bounded by predefined simulation schemes and editable slots, limiting its flexibility across circuit topologies and verification objectives. Recent agentic and neuro-symbolic approaches further advance hardware verification through structured reasoning, task decomposition, and execution feedback~\cite{yao2023react,liu2026analogverifier}. The central challenge is to translate circuit semantics into effective sequential verification decisions and accumulate reusable experience across circuits.

To this end, we propose a graph-grounded LLM agent for self-evolving analog TB generation, as illustrated in Fig.~\ref{fig1}(c). The framework progressively structures the candidate TB space by grounding generation in circuit semantics, organizing simulator-guided exploration around verified progress, and prioritizing promising revisions through accumulated verification experience. Our main contributions are summarized below.

\begin{itemize}
    \item We propose hierarchical circuit grounding that integrates deterministic structural extraction with bottom-up semantic reasoning to construct a verification-oriented graph-based intermediate representation (Graph IR). It connects functional roles, interface semantics, and verification objectives to explicit circuit entities, narrowing the candidate TB space through traceable circuit knowledge.

    \item We formulate analog TB generation as a finite-horizon Markov decision process (MDP) with scoped revisions, simulator-induced transitions, verification-aware rewards, and a verified KPI frontier. This formulation organizes sequential exploration around the accumulation and preservation of verified progress.

    \item We develop trajectory-guided self-evolution that retrieves simulator-grounded experience through graph-derived verification paths and adapts historical decisions through role normalization and safety gating. Continuous experience accumulation improves subsequent generation decisions across circuits with fixed model parameters.

    \item We evaluate the framework using six initial historical circuits and 32 distinct target circuits across three LLM backends. With five model calls, our framework surpasses the strongest independent baseline by 42.69 percentage points in average verified KPI coverage. Experience accumulation further improves coverage by 3.91 and 8.18 percentage points under five and ten model calls, respectively.
\end{itemize}

\section{Preliminaries and Related Work}
\subsection{Circuit Graph Representation}
\begin{figure}[t]
    \centering
    \includegraphics[width=\linewidth]{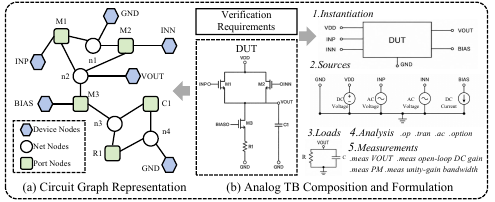}
    \caption{Device-level graph representation and analog TB formulation.}
    \label{fig2}
\end{figure}

A DUT netlist $\mathcal{N}$ can be represented as a typed device-level graph
\begin{equation}
    \mathcal{G}^{d}=\left(\mathcal{V}^{d},\mathcal{E}^{d},\mathcal{X}^{d}\right),
\end{equation}
where $\mathcal{V}^{d}$ contains devices, nets, and ports, $\mathcal{E}^{d}$ encodes typed connections between terminals and nets, and $\mathcal{X}^{d}$ records device parameters, terminal types, and port attributes. Circuit graphs have supported subcircuit annotation and hierarchical modeling~\cite{kunal2020gana,kunal2023hierarchical,wu2023circuitgnn}, electrical representation learning~\cite{hakhamaneshi2023pretraining,xu2026kclnet}, and analog topology generation~\cite{dong2023cktgnn,gao2025analoggenie}. We extend circuit graph representations toward analog verification by connecting deterministic circuit structure with functional semantics, interface roles, and KPI verification requirements. Fig.~\ref{fig2} illustrates the graph representation and analog TB formulation.

\subsection{Automated Testbench Generation}
LLM-based hardware verification has advanced through execution-based evaluation, self-checking TB generation, coverage-guided stimulus generation, and simulator-guided repair~\cite{liu2023verilogeval,qiu2024autobench,zhang2025llm4dv,qiu2025correctbench,blocklove2025edafeedback}. Analog verification further requires circuit-specific reasoning about operating conditions, simulation configurations, and physically meaningful measurements. AnalogTester employs expert-designed simulation schemes and template-guided generation~\cite{chen2025analogtester}, while AnalogVerifier integrates task decomposition and neuro-symbolic reasoning for analog verification~\cite{liu2026analogverifier,han2025dp2guard,han2026self}.

Experience-driven agents improve subsequent decisions through verbal feedback and accumulated knowledge without updating model parameters~\cite{shinn2023reflexion,zhao2024expel}. In hardware design and verification, LLM4Cov leverages execution-aware agentic learning to improve digital TB coverage~\cite{zhang2026llm4cov}, while AnalogSAGE and AnalogAgent accumulate simulator-grounded experience for analog circuit optimization~\cite{wang2025analogsage,bao2026analogagent}. Our work advances experience-driven analog TB generation for fixed DUTs by representing verification experience as role-normalized transitions, retrieving compatible decisions through graph-derived verification paths, and adapting them to target circuits while preserving verified progress.

\subsection{Problem Formulation}
Given a DUT netlist $\mathcal{N}$ and verification requirements $\mathcal{Q}$ specifying the required KPIs, the objective is to generate an analog TB $\mathcal{T}\in\Omega(\mathcal{N},\mathcal{Q})$, where $\Omega(\mathcal{N},\mathcal{Q})$ denotes the candidate TB space. Each candidate is represented as $\mathcal{T}=(\mathcal{I},\mathcal{S},\mathcal{L},\mathcal{A},\mathcal{M})$, comprising DUT instantiation and interface connections $\mathcal{I}$, excitation and bias sources $\mathcal{S}$, loading conditions $\mathcal{L}$, simulation analyses and settings $\mathcal{A}$, and KPI measurement statements $\mathcal{M}$.

Let $\mathcal{F}(\mathcal{T})\subseteq\mathcal{Q}$ denote the set of correctly verified required KPIs. A KPI is verified only when its analysis, operating conditions, source and load configurations, interface and measurement bindings, numerical result, and physical validity satisfy the corresponding verification requirements. We define verified KPI coverage as $\operatorname{Cov}(\mathcal{T},\mathcal{Q})=|\mathcal{F}(\mathcal{T})|/|\mathcal{Q}|$ and formulate analog TB generation as
\begin{equation}
\begin{aligned}
\max_{\mathcal{T}\in\Omega(\mathcal{N},\mathcal{Q})}\quad
& \operatorname{Cov}(\mathcal{T},\mathcal{Q})\\
\mathrm{s.t.}\quad
& \operatorname{Exec}(\mathcal{T})=1,\\
& \operatorname{NumValid}(\mathcal{T})=1,\\
& \operatorname{PhysValid}(\mathcal{T})=1,
\end{aligned}
\label{eq:problem_formulation}
\end{equation}
where $\operatorname{Exec}$ requires syntactically valid TBs and successful completion of all specified simulations without fatal errors or timeouts, $\operatorname{NumValid}$ requires finite and well-defined values for all emitted measurements, and $\operatorname{PhysValid}$ requires compliance with deterministic physical validity rules established before evaluation. Candidates violating any constraint receive zero coverage during evaluation.

The components of $\mathcal{T}$ are strongly coupled, and their collective validity and verification coverage are established through simulation. Local revisions may invalidate previously verified KPIs, while similar verification objectives across different circuits offer opportunities for experience reuse. These properties motivate a structured exploration of the candidate TB space through circuit grounding, verified progress preservation, and experience-guided revision.

\section{Method}
\subsection{Framework Overview}
\begin{figure}[t]
    \centering
    \includegraphics[width=\linewidth]{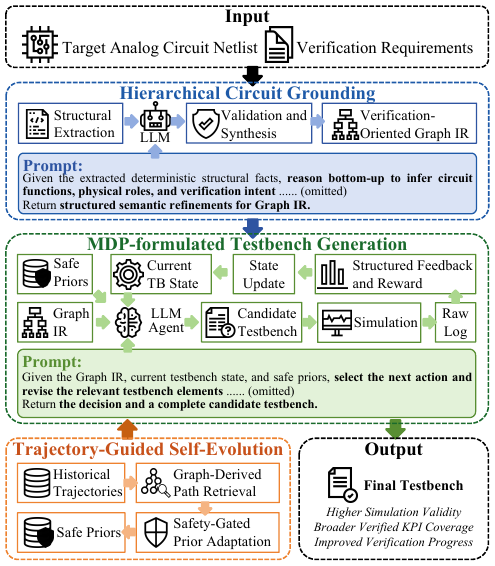}
    \caption{Overview of the proposed framework.}
    \label{fig3}
\end{figure}

As illustrated in Fig.~\ref{fig3}, the proposed framework progressively structures the candidate TB space $\Omega(\mathcal{N},\mathcal{Q})$ through three stages. Hierarchical Circuit Grounding narrows the candidate space through verification-oriented circuit semantics. MDP-formulated TB Generation organizes its exploration through simulator-guided revisions and verified progress preservation. Trajectory-guided Self-evolution prioritizes promising revision directions through accumulated verification experience and cross-circuit decision transfer.

\begin{figure}[t]
    \centering
    \includegraphics[width=\linewidth]{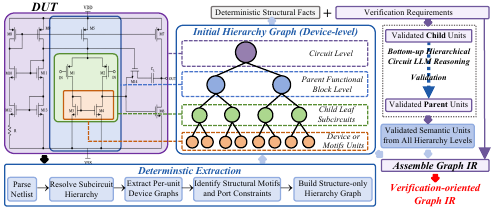}
    \caption{Hierarchical circuit grounding from deterministic structural facts to a verification-oriented Graph IR.}
    \label{fig4}
\end{figure}

\subsection{Hierarchical Circuit Grounding}
Hierarchical circuit grounding connects device-level circuit structure with the functional and verification semantics required for TB construction. As illustrated in Fig.~\ref{fig4}, we combine deterministic structural extraction with bottom-up LLM reasoning to establish traceable semantic associations across the circuit hierarchy.

\subsubsection{Bottom-up Hierarchical Circuit Reasoning}
Starting from $\mathcal{G}^{d}$, a deterministic front end resolves the hierarchy defined by the subcircuit declarations in the DUT netlist. For each subcircuit $u$, it extracts a structural fact set $\mathbf{f}_{u}$ containing its induced graph, hierarchical relations, typed connectivity, structural motifs, and port constraints. These facts establish the structural boundaries and connectivity over which the LLM infers functional and interface roles.

Let $\mathcal{H}$ denote the resolved subcircuit hierarchy and $\mathbf{F}=\{\mathbf{f}_u\}_{u\in\mathcal{U}}$ the structural facts of all reachable units. The LLM reasons over these units in bottom-up order within a single call, yielding hierarchical semantic abstractions
\begin{equation}
\widehat{\mathcal{Z}}
=
\operatorname{Check}\!\left(
\mathcal{R}_{\mathrm{LLM}}(\mathbf{F},\mathcal{H}),
\mathbf{F}
\right).
\label{eq:hierarchical_reasoning}
\end{equation}
Here, $\widehat{\mathcal{Z}}$ contains inferred circuit functions, physical and interface roles, verification relevance, and associated structural evidence. Child abstractions provide semantic context for parent-unit reasoning. Semantic hypotheses are checked against deterministic constraints, with conflicts and uncertainties explicitly recorded.

\begin{figure*}[t]
    \centering
    \includegraphics[width=\linewidth]{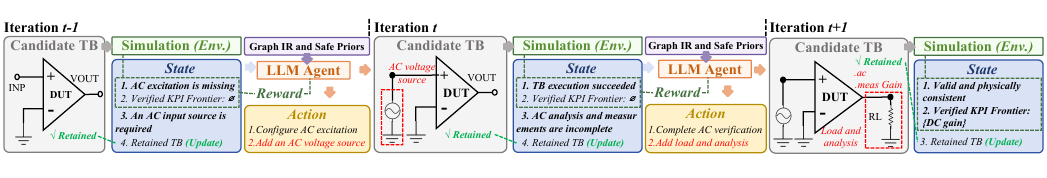}
    \caption{MDP-formulated TB generation through scoped revisions, simulator-induced transitions, and verified KPI frontier preservation.}
    \label{fig5}
\end{figure*}

\subsubsection{Verification-oriented Graph IR Construction}
The semantic abstractions are bound to parsed circuit entities through their hierarchical identifiers and assembled into the Graph IR
\begin{equation}
\mathcal{G}_{\mathrm{IR}}
=
\operatorname{Assemble}\!\left(
\mathcal{G}^{d},\mathcal{H},\widehat{\mathcal{Z}}
\right).
\label{eq:graph_ir_construction}
\end{equation}
The Graph IR separates deterministic structural facts from inferred semantics while establishing explicit associations between them. Its structural layer preserves device connectivity, hierarchy, and port constraints, while its semantic layer characterizes functional roles, interface semantics, and verification relevance.

A verification contract associates candidate KPIs with applicable analyses, interface and environment roles, operating conditions, measurement objectives, canonical names, and applicability status. For a KPI requiring a load sweep, for example, the contract connects the output interface and load role to the required analysis and measurement objective. These associations constrain the construction of $\mathcal{I},\mathcal{S},\mathcal{L},\mathcal{A},$ and $\mathcal{M}$ and establish a common semantic representation for KPI assessment during generation and cross-circuit experience transfer.

\subsection{MDP-formulated TB Generation}
Grounded in $\mathcal{G}_{\mathrm{IR}}$, we formulate exploration of the candidate space in Eq.~\eqref{eq:problem_formulation} as a finite-horizon MDP with the simulator as the environment~\cite{francoislavet2018introduction}. As illustrated in Fig.~\ref{fig5}, the agent performs scoped revisions through bounded backtracking, evaluates candidate outcomes, and accumulates verified KPI evidence.

\subsubsection{State and Action Definition}
At interaction $t$, the search state is represented as
\begin{equation}
s_t=
\left(
\mathcal{T}_t,o_t,F_t,h_t
\right),
\label{eq:mdp_state}
\end{equation}
where $\mathcal{T}_t$ is the TB selected for revision, $o_t$ contains its simulator observations and validity status, and $F_t$ denotes the set of KPIs with accepted verification evidence across explored candidates. The history $h_t$ maintains explored candidates, frontier evidence, revision outcomes, and transition-derived decision context.

The revision action is defined as
\begin{equation}
a_t=
\left(
\kappa_t,g_t,c_t,
\mathcal{C}^{\mathrm{edit}}_t,
\mathcal{C}^{\mathrm{keep}}_t
\right),
\label{eq:mdp_action}
\end{equation}
where $\kappa_t$ specifies the revision category, $g_t$ identifies the targeted failure or uncovered KPI, and $c_t$ denotes the target curriculum level. The sets $\mathcal{C}^{\mathrm{edit}}_t$ and $\mathcal{C}^{\mathrm{keep}}_t$ specify the TB components to revise and preserve, respectively.

Conditioned on $s_t$, $\mathcal{G}_{\mathrm{IR}}$, and historical priors $\mathcal{P}_t$, the LLM jointly selects $a_t$ and generates a complete candidate $\widetilde{\mathcal{T}}_{t+1}$ within one interaction. The curriculum organizes exploration from operating-point characterization toward increasingly comprehensive verification, while the revision scope preserves configurations supporting established KPI evidence.

\subsubsection{Simulator-induced Transition and Reward}
The candidate $\widetilde{\mathcal{T}}_{t+1}$ undergoes structural validation and simulation, yielding an observation $\widetilde{o}_{t+1}$ that contains execution status, diagnostic evidence, measurement results, and KPI completion states. For evaluable candidates, the internal search reward is defined as
\begin{equation}
\begin{aligned}
r_t=\Phi_t\big(
& R_{\mathrm{tier}}(c_t)
+\lambda_{\mathrm{cov}}\rho_{t+1}\\
&-\boldsymbol{\lambda}_{p}^{\top}\mathbf{n}_{t+1}
+b_{t+1}
\big).
\end{aligned}
\label{eq:transition_reward}
\end{equation}
Here, $R_{\mathrm{tier}}(c_t)$ assigns the curriculum-dependent base reward, and $\rho_{t+1}$ measures internal KPI completion. The vector $\mathbf{n}_{t+1}$ contains the numbers of failed, missing, and partially completed KPIs, weighted by $\boldsymbol{\lambda}_{p}$ in the same order. The term $b_{t+1}$ accounts for auxiliary reward adjustments, and $\Phi_t$ enforces observation-dependent reward constraints. The resulting reward guides sequential revisions and characterizes historical transition quality.

The verified KPI frontier evolves through evidence accumulation
\begin{equation}
F_{t+1}
=
F_t\cup
\mathcal{B}\left(
\widetilde{\mathcal{T}}_{t+1},
\widetilde{o}_{t+1}
\right),
\label{eq:retained_state_update}
\end{equation}
where $\mathcal{B}$ returns the set of KPIs satisfying the internal frontier acceptance criteria. Each frontier entry records its measurement evidence, operating conditions, and source candidate, and is updated when stronger evidence becomes available.

The agent records evaluated transitions in $h_{t+1}$ and selects promising candidates for subsequent revisions according to validity, KPI completion, and reward. Bounded backtracking preserves established evidence while exploring alternative verification configurations. Upon termination, compatible frontier candidates are selected or composed into a final TB and checked through simulation. Only KPIs verified in the final TB contribute to the reported evaluation metrics.

\subsection{Trajectory-guided Self-evolution}
\begin{figure}[t]
    \centering
    \includegraphics[width=\linewidth]{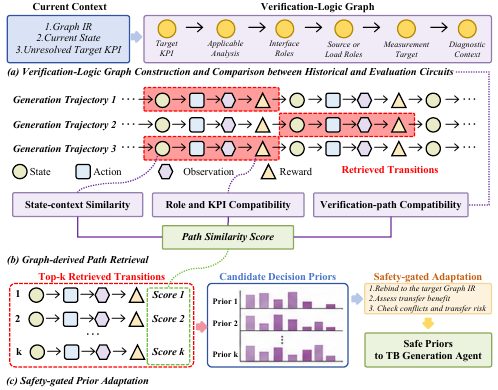}
    \caption{Trajectory-guided self-evolution through graph-derived path retrieval and safety-gated prior adaptation.}
    \label{fig6}
\end{figure}

Trajectory-guided self-evolution transforms simulator-grounded experience into transferable decision knowledge. As illustrated in Fig.~\ref{fig6}, historical verification experience is retrieved through compatible verification paths and adapted to the target circuit. Accumulated experience guides subsequent generation decisions with fixed model parameters.

\subsubsection{Graph-derived Path Retrieval}
We derive verification-logic paths from the Graph IR to characterize the semantic procedures required for KPI verification. Each path connects verification objectives with applicable analyses, interface roles, external proxies, measurement targets, and available diagnostic context. Circuit-specific identifiers are normalized into functional roles to obtain a transferable path signature $\sigma$.

The historical repository stores experience records derived from simulator-grounded transitions, including revision strategies, verification conditions, and observed outcomes. Given a query signature $\sigma$ and a historical experience $\tau^i$, let $\boldsymbol{\phi}_i=\boldsymbol{\phi}(\sigma,\tau^i)$ denote their semantic similarity vector. The retrieval score is defined as
\begin{equation}
\operatorname{Score}(\sigma,\tau^i)
=
\min\left\{
1,\omega_\sigma
\left(\mathbf{w}_i^{\top}\boldsymbol{\phi}_i+b_{\mathrm{type}}\right)
\right\}.
\label{eq:retrieval_score}
\end{equation}
The vector $\boldsymbol{\phi}_i\in[0,1]^9$ captures token overlap, path ordering, circuit class, port roles, KPI semantics, proxy requirements, failure and action context, curriculum level, and physical constraints. Token overlap and path ordering are measured using weighted Jaccard similarity and normalized longest common subsequence, respectively.

The normalized weights $\mathbf{w}_i$ depend on the experience type, emphasizing the semantic dimensions relevant to each revision strategy. The query weight $\omega_\sigma$ reflects verification-path importance, while $b_{\mathrm{type}}$ rewards matching path types. Retrieval selects up to $k$ experiences through similarity ranking, with relaxed matching and KPI diversity when initial matches are insufficient.

\subsubsection{Safety-gated Prior Adaptation}
Historical experiences retain role-level revision objectives, verification conditions, and observed outcomes. Their applicability is assessed through target role availability, KPI and proxy compatibility, physical constraints, and historical transition quality. The transfer decision and adapted prior are defined as
\begin{equation}
\begin{aligned}
\Gamma^i
&=
\operatorname{Gate}\left(
\sigma,\tau^i,\mathcal{G}_{\mathrm{IR}}
\right),\\
\eta^i
&=
\operatorname{Adapt}\left(
\tau^i,\mathcal{G}_{\mathrm{IR}},\Gamma^i
\right),
\end{aligned}
\label{eq:safety_gate}
\end{equation}
where $\Gamma^i\in\{\mathrm{Allow},\mathrm{Downgrade},
\mathrm{Block}\}$ determines the permitted transfer scope. Compatible experiences provide role-level revision strategies, while partially compatible experiences provide restricted measurement or diagnostic guidance. Conflicting experiences are excluded.

Historical priors are prepared after circuit grounding and combined with the evolving trajectory context to form $\mathcal{P}_t$ during generation. These priors guide action selection and target-side role binding, with their effects assessed through simulator feedback. Under growing history, completed trajectories are incorporated after task evaluation to guide subsequent circuits.

\section{Experiments}
\subsection{Experimental Setup}

\subsubsection{Benchmarks and Data Split.}
Our benchmark comprises 38 distinct analog circuits across eight categories. The original collection includes ten circuits each for low-dropout regulators (LDOs), bandgap references (BGRs), and operational amplifiers (OPAMPs), with 14--49 resolved logical devices and hierarchy depths of two to three. Eight additional circuits are drawn from the IEEE P2427 benchmark collection~\cite{p2427_benchmark}: LDO, BANDGAP, and PLL from the Infineon AMS suite (v3.0), and POR, OPAMP, COMP, OSC, and DAC8B from the ITC 2017 AMS suite (v2.2). Two circuits are randomly selected from each original category, yielding six initial historical circuits and 32 distinct target circuits.

The 32 target circuits comprise 180 predefined core KPIs shared across all methods, with additional circuit-relevant KPIs autonomously explored during generation. The complete circuit inventory and core KPI specifications are provided in the appendix.

\subsubsection{Evaluation Metrics.}
Following Eq.~\eqref{eq:problem_formulation}, we employ three cumulative simulation validity criteria, Sim-Eval0 (SE0), Sim-Eval1 (SE1), and Sim-Eval2 (SE2), corresponding to execution, numerical, and physical validity, respectively. A fixed offline evaluator shared by all methods determines validity and verified KPIs from the predefined verification requirements, generated TBs, and simulator outputs.

Let $\mathrm{SE}_j(\mathcal{T})\in\{0,1\}$ denote the outcome of validity criterion $j$. We define the joint validity gate as $g(\mathcal{T})=\prod_{j=0}^{2}\mathrm{SE}_j(\mathcal{T})$. Verified KPI Coverage (VKC) and Verification Breadth Score (VBS) are defined as
\begin{equation}
\begin{aligned}
\mathrm{VKC}(\mathcal{T})
&=
g(\mathcal{T})
\frac{|\mathcal{F}(\mathcal{T})|}{|\mathcal{Q}|},\\
\mathrm{VBS}(\mathcal{T})
&=
g(\mathcal{T})
\frac{
|\mathcal{F}(\mathcal{T})|+
|\mathcal{F}_{\mathrm{extra}}(\mathcal{T})|
}{|\mathcal{Q}|},
\end{aligned}
\label{eq:evaluation_metrics}
\end{equation}
where $\mathcal{F}_{\mathrm{extra}}(\mathcal{T})$ contains autonomously discovered and correctly verified circuit-relevant KPIs beyond the required set, with duplicates excluded through canonicalization. VKC measures required KPI completion, while VBS captures verification breadth and may exceed $100\%$. Both metrics vanish when any validity criterion fails.

\subsubsection{Baseline Methods.}
We compare our framework with four representative methods. \emph{Interactive LLM} generates TBs directly from DUT netlists and verification requirements and iteratively revises them using simulator logs. \emph{AnalogTester} employs expert-designed simulation schemes and template-guided generation~\cite{chen2025analogtester}. We adapt and tune its official template core while retaining its original simulation settings. \emph{ReAct} interleaves reasoning, actions, and environmental observations during simulator-guided generation~\cite{yao2023react}. \emph{AnalogVerifier} integrates task decomposition, dependency-aware scheduling, numerical grounding, and closed-loop repair through a neuro-symbolic verification framework~\cite{liu2026analogverifier}.

\begin{table*}[t]
    \centering
    \small
    \begin{tabular}{@{}lcccccc@{}}
        \toprule
        \multirow{2}{*}{\textbf{Method}}
        & \multicolumn{2}{c}{\textbf{Qwen}}
        & \multicolumn{2}{c}{\textbf{GPT}}
        & \multicolumn{2}{c}{\textbf{Gemini}} \\
        \cmidrule(lr){2-3}
        \cmidrule(lr){4-5}
        \cmidrule(lr){6-7}
        & VKC & VBS & VKC & VBS & VKC & VBS \\
        \midrule
        \multicolumn{7}{@{}l}{\textit{Five LLM Calls ($K=5$)}} \\
        Interactive LLM
        & $2.67\pm3.65$ & $3.00\pm4.15$
        & $1.33\pm2.98$ & $9.33\pm3.25$
        & $5.33\pm2.98$ & $7.33\pm7.51$ \\
        AnalogTester
        & $14.33\pm5.35$ & $16.33\pm6.17$
        & $11.33\pm4.31$ & $16.67\pm11.30$
        & $12.00\pm4.15$ & $14.00\pm6.73$ \\
        ReAct
        & $24.75\pm1.13$ & $30.50\pm2.26$
        & $27.83\pm3.74$ & $33.42\pm2.03$
        & $29.83\pm1.37$ & $35.88\pm1.68$ \\
        AnalogVerifier
        & $30.21\pm2.21$ & $36.13\pm2.33$
        & $37.33\pm0.99$ & $38.88\pm0.73$
        & $33.67\pm1.55$ & $42.17\pm2.07$ \\
        \textbf{Ours}
        & $\mathbf{75.31}\pm1.56$ & $\mathbf{82.71}\pm2.17$
        & $\mathbf{79.34}\pm2.27$ & $\mathbf{86.24}\pm2.92$
        & $\mathbf{74.62}\pm2.68$ & $\mathbf{81.34}\pm2.31$ \\
        \midrule
        \multicolumn{7}{@{}l}{\textit{Ten LLM Calls ($K=10$)}} \\
        Interactive LLM
        & $15.27\pm1.85$ & $22.38\pm1.98$
        & $18.92\pm2.23$ & $25.00\pm2.42$
        & $20.06\pm1.03$ & $25.67\pm1.67$ \\
        AnalogTester
        & $16.75\pm2.37$ & $23.58\pm1.74$
        & $20.40\pm2.86$ & $26.21\pm1.86$
        & $22.04\pm2.02$ & $28.58\pm1.89$ \\
        ReAct
        & $29.79\pm0.79$ & $36.13\pm1.42$
        & $32.50\pm1.00$ & $38.17\pm0.80$
        & $33.71\pm1.53$ & $43.42\pm1.82$ \\
        AnalogVerifier
        & $33.65\pm2.57$ & $40.85\pm1.43$
        & $41.46\pm1.85$ & $43.63\pm2.27$
        & $37.67\pm2.59$ & $45.88\pm1.60$ \\
        \textbf{Ours}
        & $\mathbf{76.21}\pm1.40$ & $\mathbf{86.42}\pm1.40$
        & $\mathbf{81.21}\pm2.77$ & $\mathbf{89.56}\pm3.72$
        & $\mathbf{77.33}\pm3.68$ & $\mathbf{88.35}\pm1.51$ \\
        \bottomrule
    \end{tabular}
    \caption{Comparative results on 32 target circuits across three LLM backends and two call budgets. Results are reported as mean $\pm$ standard deviation over five independent runs (\%). Our framework uses frozen history. Bold indicates the highest mean under each setting.}
    \label{tab:comparison_results}
\end{table*}

\subsubsection{Implementation Details.}
All TBs are simulated using HSPICE on a Linux server with Qwen3.7-Max~\cite{yang2025qwen3}, GPT-5.5 Instant~\cite{openai2025gpt5}, and Gemini 3.7 Flash~\cite{googledeepmind2026gemini3} as LLM backends. We evaluate budgets of $K=5$ and $K=10$ LLM calls per target circuit, including hierarchical circuit grounding where applicable. All methods share the same verification requirements, model configurations, simulator settings, and offline evaluation protocol. Structured feedback (SF) is deterministically derived from simulator logs.

The six curriculum levels use base rewards of $(0.42,0.55,0.62,0.74,0.82,0.90)$, with $\lambda_{\mathrm{cov}}=0.18$ and $\boldsymbol{\lambda}_{p}=(0.05,0.03,0.025)^{\top}$. The internal KPI completion score assigns credits of $1$, $0.45$, and $0.25$ to passed, partial, and unavailable KPIs, respectively, and zero otherwise, averaged over the evaluated KPIs. Historical retrieval uses $k=4$ and an initial similarity threshold of $0.32$. We set $\omega_\sigma=\sqrt{\max(w_\sigma,0.1)}$, where $w_\sigma$ is the query path weight, and $b_{\mathrm{type}}=0.04$ for matching path types and zero otherwise. Reward and retrieval settings are fixed across circuits and backends.

The trajectory repository is initialized using six historical circuits. Under frozen history, target circuits are evaluated independently with a fixed repository. Under growing history, target circuits are processed in randomized order, and completed trajectories are incorporated after task evaluation.

For each method, backend, and call budget, we conduct five independent evaluation runs. Within each run, VKC and VBS are macro-averaged over the 32 target circuits. We report the mean and standard deviation across runs. Backend-averaged results are computed by equally weighting the three backend means.

\subsection{Main Results}
Table~\ref{tab:comparison_results} presents the comparative results across three LLM backends and two call budgets. With five LLM calls, our framework achieves backend-averaged VKC and VBS of $76.42\%$ and $83.43\%$, surpassing the strongest independent baseline by $42.69$ and $44.37$ percentage points, respectively. Increasing the budget to ten calls further improves VKC and VBS to $78.25\%$ and $88.11\%$, maintaining advantages of $40.66$ and $44.66$ percentage points.

Our framework with five calls outperforms all independent baselines operating with ten calls across all three backends. These results highlight the value of organizing verification around explicit circuit semantics, structured revisions, and established verification progress. The advantage of the proposed framework exceeds the gains obtained by increasing the interaction budget of competing methods.

\begin{table*}[t]
    \centering
    \small
    \begin{tabular}{@{}lcccccc@{}}
        \toprule
        \multirow{2}{*}{\textbf{Variant}}
        & \multicolumn{2}{c}{\textbf{Qwen}}
        & \multicolumn{2}{c}{\textbf{GPT}}
        & \multicolumn{2}{c}{\textbf{Gemini}} \\
        \cmidrule(lr){2-3}
        \cmidrule(lr){4-5}
        \cmidrule(lr){6-7}
        & VKC & VBS & VKC & VBS & VKC & VBS \\
        \midrule
        \multicolumn{7}{@{}l}{\textit{Five LLM Calls ($K=5$)}} \\
        Variant 1
        & $51.33\pm2.98$ & $60.33\pm5.94$
        & $56.33\pm5.94$ & $59.00\pm7.13$
        & $53.33\pm9.65$ & $65.00\pm6.01$ \\
        Variant 2
        & $41.67\pm6.56$ & $42.00\pm5.58$
        & $41.67\pm3.91$ & $44.00\pm8.87$
        & $40.33\pm6.81$ & $46.67\pm4.56$ \\
        Variant 3
        & $55.33\pm8.20$ & $63.00\pm9.82$
        & $49.33\pm6.30$ & $61.67\pm8.42$
        & $56.67\pm2.89$ & $65.00\pm3.73$ \\
        \textbf{Full}
        & $\mathbf{75.31}\pm1.56$ & $\mathbf{82.71}\pm2.17$
        & $\mathbf{79.34}\pm2.27$ & $\mathbf{86.24}\pm2.92$
        & $\mathbf{74.62}\pm2.68$ & $\mathbf{81.34}\pm2.31$ \\
        \midrule
        \multicolumn{7}{@{}l}{\textit{Ten LLM Calls ($K=10$)}} \\
        Variant 1
        & $63.33\pm7.11$ & $70.00\pm6.94$
        & $61.67\pm5.09$ & $69.50\pm5.88$
        & $61.50\pm6.16$ & $69.50\pm4.72$ \\
        Variant 2
        & $51.33\pm5.60$ & $57.67\pm5.84$
        & $46.33\pm5.37$ & $56.33\pm6.23$
        & $48.33\pm6.19$ & $54.50\pm7.03$ \\
        Variant 3
        & $63.50\pm6.26$ & $69.50\pm4.85$
        & $65.33\pm6.42$ & $70.33\pm7.15$
        & $63.17\pm7.72$ & $70.50\pm5.39$ \\
        \textbf{Full}
        & $\mathbf{76.21}\pm1.40$ & $\mathbf{86.42}\pm1.40$
        & $\mathbf{81.21}\pm2.77$ & $\mathbf{89.56}\pm3.72$
        & $\mathbf{77.33}\pm3.68$ & $\mathbf{88.35}\pm1.51$ \\
        \bottomrule
    \end{tabular}
    \caption{Stage-level ablation results on 32 target circuits. Variants 1, 2, and 3 remove Hierarchical Circuit Grounding, MDP-formulated TB Generation, and Trajectory-guided Self-evolution, respectively. Results are reported as mean $\pm$ standard deviation over five independent runs (\%). Bold indicates the highest mean under each setting.}
    \label{tab:ablation_results}
\end{table*}

\subsection{Framework Analysis}

\subsubsection{Matched Information and Feedback.}
\begin{figure}[tb]
    \centering
    \includegraphics[width=\linewidth]{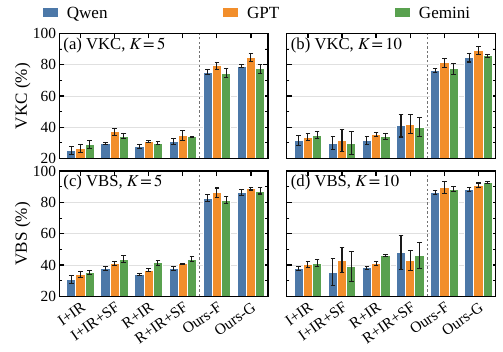}
    \caption{Framework analysis across three LLM backends. VKC and VBS are shown in the top and bottom rows, respectively, under five calls (left) and ten calls (right). I and R denote Interactive LLM and ReAct. IR and SF denote shared Graph IR and structured feedback. Ours-F and Ours-G represent frozen and growing history. Bars and error bars indicate the mean and standard deviation over five independent runs. Vertical axes span $20\%$ to $100\%$.}
    \label{fig:framework_analysis}
\end{figure}

We provide Interactive LLM and ReAct with our Graph IR and SF to examine the effects of circuit representations and structured simulator observations. Under five calls, providing Graph IR increases backend-averaged VKC from $3.11\%$ to $26.85\%$ for Interactive LLM and from $27.47\%$ to $29.57\%$ for ReAct. Incorporating SF further increases their coverage to $33.70\%$ and $33.21\%$, respectively, as shown in Fig.~\ref{fig:framework_analysis}(a).

The effectiveness of SF varies with the revision strategy. Under ten calls, it increases the VKC of ReAct from $33.77\%$ to $41.00\%$, while the VKC of Interactive LLM decreases from $33.42\%$ to $30.39\%$, as shown in Fig.~\ref{fig:framework_analysis}(b). Our framework maintains a coverage advantage of $37.25$ percentage points over the strongest matched control under the same budget. These results indicate that circuit semantics and structured observations provide valuable verification context, whose effectiveness also depends on how revision decisions are organized.

\subsubsection{Ablation Studies.}
We construct three variants corresponding to the three framework stages. Variant~1 removes Hierarchical Circuit Grounding and restricts historical guidance to information compatible with the raw netlist context. Variant~2 retains the Graph IR but replaces MDP-formulated TB Generation with iterative simulator-guided revision, removing structured states and actions, transition rewards, and verified frontier preservation. Variant~3 removes historical retrieval and prior adaptation while retaining the first two stages. Dependent operations are adapted to the information available in each variant.

As shown in Table~\ref{tab:ablation_results}, removing circuit grounding reduces backend-averaged VKC by $22.76$ and $16.08$ percentage points under five and ten calls, respectively. Removing MDP-formulated generation causes the largest degradation, reducing VKC to $41.22\%$ and $48.66\%$ under the two budgets. Removing trajectory-guided self-evolution decreases VKC by $22.65$ and $14.25$ percentage points, respectively.

The degradation across all variants supports the complementary roles of circuit grounding, structured sequential exploration, and historical decision reuse. The larger contributions of circuit grounding and historical experience under five calls highlight their value in budget-constrained exploration.

\subsubsection{Experience Accumulation.}
We investigate experience accumulation by extending the initial repository with completed trajectories during sequential target circuit evaluation. As shown in Fig.~\ref{fig:framework_analysis}, growing history improves both VKC and VBS across all three backends and both call budgets.

Backend-averaged VKC increases from $76.42\%$ to $80.33\%$ under five calls and from $78.25\%$ to $86.43\%$ under ten calls. The corresponding VBS increases by $3.93$ and $2.51$ percentage points. The consistent improvements demonstrate the value of accumulating simulator-grounded experience to guide subsequent generation decisions.

\section{Conclusion}
We presented a graph-grounded LLM agent for self-evolving analog TB generation. The framework progressively structures the candidate TB space through hierarchical circuit grounding, MDP-formulated exploration with verified progress preservation, and trajectory-guided experience transfer. Experiments with six initial historical circuits and 32 distinct target circuits across three LLM backends demonstrate that the framework achieves an average VKC of $76.42\%$ within five model calls, surpassing the strongest independent baseline by $42.69$ percentage points. Experience accumulation further increases VKC from $78.25\%$ to $86.43\%$ under ten model calls. These results demonstrate the effectiveness of integrating circuit semantics, sequential decision making, and accumulated verification experience for automated analog TB generation.

\section*{Acknowledgments}
This work is supported in part by National Key Research and Development Program of China (No.~2023YFB4402900), the National Natural Science Foundation of China (No.~92573108 and 62304197), the Key R\&D Program of Guangdong Province (Project No.~2021B1101270006), the Jiangsu Provincial Science and Technology Major Special Project (Grant No.~BG2024032), and the Big Data Computing Center of Southeast University.

\bibliography{CameraReady}

\clearpage
\clearpage
\appendix

\renewcommand{\thesection}{\Alph{section}}
\renewcommand{\thesubsection}{\thesection.\arabic{subsection}}
\setcounter{secnumdepth}{2}

\section{Appendix}
\label{sec:appendix}

\setcounter{equation}{0}
\renewcommand{\theequation}{A.\arabic{equation}}

\setcounter{table}{0}
\renewcommand{\thetable}{A\arabic{table}}

\setcounter{figure}{0}
\renewcommand{\thefigure}{A\arabic{figure}}

This appendix presents the technical implementation of the proposed framework, the complete benchmark composition and core KPI specifications, the detailed evaluation protocol, and supplementary experimental results.


\subsection{Graph IR Schema and Validation}
\label{app:graph_ir}

\subsubsection{Deterministic Structural Extraction.}

The verification-oriented Graph IR establishes a common representation for circuit understanding, TB generation, and historical experience retrieval. Given a DUT netlist $\mathcal{N}$, deterministic parsing constructs the typed device-level graph $\mathcal{G}^{d}$ and resolves the hierarchy $\mathcal{H}$ defined by the subcircuit declarations.

For each reachable hierarchy unit $u$, the structural facts are represented as
\begin{equation}
\mathbf{f}_u=
\left(
\mathcal{G}_u^{d},
\mathcal{H}_u,
\mathcal{R}_u,
\mathcal{C}_u
\right),
\label{eq:app_structural_facts}
\end{equation}
where $\mathcal{G}_u^{d}$ denotes its local device-level graph, $\mathcal{H}_u$ describes its hierarchical relations, $\mathcal{R}_u$ contains structural patterns and typed connectivity, and $\mathcal{C}_u$ records structural and interface constraints.

Hierarchy-qualified identifiers distinguish circuit entities belonging to different subcircuit instances and maintain their correspondence to the original netlist. The structural facts of all reachable units form the collection $\mathbf{F}=\{\mathbf{f}_u\}_{u\in\mathcal{U}}$, which provides the deterministic context for hierarchical semantic reasoning.

\subsubsection{Hierarchical Semantic Reasoning.}

The LLM receives the structural fact collection and resolved hierarchy within a single grounding call. Reasoning proceeds from leaf-level structures toward higher-level functional blocks and the target DUT.

For each hierarchy unit, the semantic abstraction describes its inferred circuit function, physical roles, interface roles, structural evidence, and verification relevance. Child-unit abstractions provide semantic context for interpreting parent units and their functional interactions.

The semantic hypotheses are checked against deterministic structural information, including entity existence, hierarchy membership, terminal connectivity, port correspondence, and protected structural constraints. Conflicts and uncertainties are explicitly recorded, preserving the distinction between parsed structural facts and inferred semantics.

The resulting semantic abstractions are bound to the original circuit entities through their hierarchical identifiers and assembled into the Graph IR according to Eq.~\eqref{eq:graph_ir_construction}. Table~\ref{tab:graph_ir_schema} summarizes the principal information represented in the Graph IR.

\begin{table*}[t]
\centering
\small
\begin{tabularx}{\textwidth}{@{}l l X@{}}
\toprule
\textbf{Layer}
& \textbf{Information}
& \textbf{Description} \\
\midrule
Structural
& Device entities
& Device types, parameters, terminals, and hierarchy-qualified identifiers. \\

Structural
& Net and port entities
& Circuit connectivity, external interfaces, and terminal associations. \\

Structural
& Hierarchy relations
& Parent and child subcircuit relations and instance membership. \\

Structural
& Structural constraints
& Parsed connectivity, protected interfaces, structural motifs, and circuit invariants. \\

Semantic
& Functional roles
& Inferred functions of circuit units and their relationships. \\

Semantic
& Interface roles
& Signal, supply, return, bias, control, and load-related roles. \\

Semantic
& Verification relevance
& Candidate verification objectives and circuit-specific applicability. \\

Semantic
& Evidence and uncertainty
& Structural references, consistency annotations, and unresolved hypotheses. \\

Verification
& Analysis requirements
& Applicable analyses and simulation configurations for candidate KPIs. \\

Verification
& Environment roles
& Required excitation, loading, bias, and external proxy conditions. \\

Verification
& Measurement objectives
& Target quantities, canonical KPI names, and applicable measurement conditions. \\
\bottomrule
\end{tabularx}
\caption{Principal information represented in the verification-oriented Graph IR.}
\label{tab:graph_ir_schema}
\end{table*}

\subsubsection{Verification Contracts.}

A verification contract connects circuit semantics with executable verification procedures. The contract associated with a candidate KPI $q$ can be abstracted as
\begin{equation}
\mathcal{C}_q=
\left(
q,
\mathcal{A}_q,
\mathcal{R}_q,
\mathcal{E}_q,
\mathcal{M}_q,
\chi_q
\right),
\label{eq:app_verification_contract}
\end{equation}
where $q$ denotes its canonical identifier, $\mathcal{A}_q$ specifies applicable analyses, $\mathcal{R}_q$ contains required circuit roles, $\mathcal{E}_q$ describes operating and environmental conditions, $\mathcal{M}_q$ specifies the measurement objective, and $\chi_q$ records applicability.

For example, a load-regulation contract associates the output interface with a controllable load, specifies the load variation under the corresponding operating conditions, and identifies the output-voltage response as the measurement objective.

These associations constrain the construction of DUT connections, sources, loads, analyses, and measurement statements. They also provide the semantic context for role-normalized historical retrieval.

The candidate KPIs inferred during grounding guide the generation process, while the predefined core KPI set establishes the required experimental verification objectives. Additional circuit-relevant KPIs may be discovered during generation.


\subsection{Sequential Generation and Reward Design}
\label{app:sequential_generation}

\subsubsection{Structured Revision and Bounded Backtracking.}

The generation agent maintains the structured search state defined in Eq.~\eqref{eq:mdp_state}, including the TB selected for revision, simulator observations, accumulated KPI evidence, and previous transition context.

At each interaction, the agent selects a revision objective, identifies the corresponding curriculum level, determines the TB components to modify or preserve, and generates a complete candidate TB.

Structural validation and simulation produce an observation containing execution status, numerical measurements, physical consistency, KPI completion states, and diagnostic evidence. The resulting transition is recorded and used to guide subsequent revision decisions.

The bounded backtracking mechanism retains explored candidates and their associated outcomes. When a revision path becomes unproductive, the agent can revisit an earlier candidate and explore an alternative configuration. This organization supports both local refinement and the reuse of established verification evidence under a finite interaction budget.

\subsubsection{Curriculum-based Search Reward.}

The internal search reward organizes exploration around progressively richer verification objectives. Six curriculum levels are indexed by $c\in\{0,1,2,3,4,5\}$, with base rewards
\begin{equation}
\mathbf{r}_{\mathrm{base}}
=
(0.42,0.55,0.62,0.74,0.82,0.90).
\label{eq:app_base_rewards}
\end{equation}

For a candidate evaluated at a given curriculum level, let $N$ denote the number of evaluated internal KPI items. Their completion statuses contribute to the internal coverage score
\begin{equation}
\rho=
\begin{cases}
\displaystyle
\frac{
n_{\mathrm{pass}}
+0.45n_{\mathrm{partial}}
+0.25n_{\mathrm{unavailable}}
}{N},
& N>0,\\[6pt]
0,&N=0,
\end{cases}
\label{eq:app_internal_coverage}
\end{equation}
where $n_{\mathrm{pass}}$, $n_{\mathrm{partial}}$, and $n_{\mathrm{unavailable}}$ count the corresponding internal KPI statuses.

Partial and unavailable statuses provide intermediate characterization signals during exploration. Final experimental coverage is determined through the independent evaluation protocol described in Appendix~\ref{app:evaluation_protocol}.

Let
\begin{equation}
\mathbf{n}
=
\left(
n_{\mathrm{fail}},
n_{\mathrm{missing}},
n_{\mathrm{partial}}
\right)^{\top}
\end{equation}
denote the numbers of failed, missing, and partially completed KPI items. The corresponding penalty weights are
\begin{equation}
\boldsymbol{\lambda}_{p}
=
(0.05,0.03,0.025)^{\top}.
\end{equation}

The auxiliary reward adjustment is
\begin{equation}
\begin{aligned}
b={}&
-0.08\mathbb{I}[N=0]\\
&+0.10\mathbb{I}[c\geq1]
\mathbb{I}[n_{\mathrm{pass}}+n_{\mathrm{partial}}>0]\\
&+0.08\mathbb{I}[c\geq1]
\mathbb{I}[\mathrm{DCStatus}\neq\mathrm{failed}],
\end{aligned}
\label{eq:app_reward_adjustment}
\end{equation}
where $\mathbb{I}[\cdot]$ denotes the indicator function.

The adjusted base reward is
\begin{equation}
u=
R_{\mathrm{tier}}(c)
-\boldsymbol{\lambda}_{p}^{\top}\mathbf{n}
+b.
\end{equation}

For candidates with failed DC convergence, the adjusted base reward is capped before adding the coverage term. The intermediate reward is therefore
\begin{equation}
\widetilde{r}
=
\begin{cases}
\min(u,0.35)+0.18\rho,
& \mathrm{DCStatus}=\mathrm{failed},\\
u+0.18\rho,
& \mathrm{otherwise}.
\end{cases}
\label{eq:app_intermediate_reward}
\end{equation}

Observation-dependent caps are subsequently applied according to physical consistency, measurement behavior, and curriculum completion. Table~\ref{tab:reward_parameters} summarizes the reward parameters and constraints.

\begin{table}[t]
\centering
\small
\begin{tabularx}{\columnwidth}{@{}X c@{}}
\toprule
\textbf{Reward component}
& \textbf{Value} \\
\midrule
Passed KPI credit & 1.00 \\
Partial KPI credit & 0.45 \\
Unavailable KPI credit & 0.25 \\
Coverage weight $\lambda_{\mathrm{cov}}$ & 0.18 \\
Failed KPI penalty & 0.05 \\
Missing KPI penalty & 0.03 \\
Partial KPI penalty & 0.025 \\
Empty KPI status penalty & 0.08 \\
Passed or partial KPI bonus & 0.10 \\
DC non-failure bonus & 0.08 \\
\midrule
DC failure reward cap & 0.35 \\
Physical invalidity cap & 0.58 \\
Transient-related suspect cap & 0.60 \\
Other physical suspect cap & 0.72 \\
Failed AC boundary metric cap & 0.68 \\
Incomplete advanced curriculum cap & 0.86 \\
\midrule
Minimum reward & 0.00 \\
Maximum reward & 0.98 \\
\bottomrule
\end{tabularx}
\caption{Internal search reward parameters and observation-dependent reward constraints.}
\label{tab:reward_parameters}
\end{table}

The applicable reward caps are combined with clipping to $[0,0.98]$. A final cap of $0.35$ is retained for failed DC convergence. Together, these operations implement the observation-dependent reward operator $\Phi_t$ in Eq.~\eqref{eq:transition_reward}.

Candidates that fail before detailed numerical evaluation receive failure-specific rewards, and their diagnostics remain available for subsequent repair.

The reward provides structured feedback for sequential revision and historical experience assessment with fixed model parameters.

\subsubsection{Verified KPI Frontier.}

The verified KPI frontier preserves accepted measurement evidence across explored candidates. Each frontier entry records its canonical KPI identifier, numerical result, relevant simulator evidence, experiment conditions, source candidate, and validity information.

A candidate contributes to the valid frontier when its extracted evidence satisfies the internal acceptance criteria. Evidence that remains useful for diagnosis but does not satisfy the acceptance criteria is maintained separately in a diagnostic frontier.

The set-level frontier update follows Eq.~\eqref{eq:retained_state_update}. For a KPI already represented in the frontier, its associated evidence can be updated when a stronger measurement result becomes available.

This representation preserves established verification evidence while allowing the search to explore different simulation configurations and measurement objectives.

\subsubsection{Final TB Construction and Validation.}

At termination, the framework selects or composes a final TB from compatible explored candidates. A candidate containing the relevant verified configurations can directly serve as the final artifact. Otherwise, compatible verification sections may be reconciled into a single HSPICE TB using separate simulation configurations, including \texttt{.ALTER} sections where applicable.

The composed TB undergoes structural validation and simulation. When the composition violates compatibility or validity constraints, the framework retains an available fallback candidate.

The accumulated frontier provides search evidence, whereas the delivered TB represents the executable verification artifact. The final experimental VKC and VBS are determined from the delivered TB rather than the union of intermediate KPI discoveries.


\subsection{Historical Experience Retrieval and Safety Gating}
\label{app:historical_retrieval}

\subsubsection{Historical Experience Representation.}

Historical experience is derived from simulator-grounded generation trajectories. An individual transition is represented as
\begin{equation}
\tau_t=
\left(
s_t,
a_t,
\widetilde{o}_{t+1},
r_t,
\Delta F_t
\right),
\label{eq:app_transition}
\end{equation}
where $s_t$ denotes the generation context, $a_t$ describes the revision decision, $\widetilde{o}_{t+1}$ records the resulting observation, $r_t$ is the internal reward, and $\Delta F_t$ summarizes changes in frontier evidence.

The historical repository associates transition records with role-normalized verification paths, revision strategies, verification conditions, and observed outcomes.

The experience categories include syntax repair, measurement construction, topology-related revision, and repair-policy guidance. These categories describe the nature of transferable experience and determine the relative importance of retrieval features.

Source-specific instance names, port identifiers, and numerical settings are separated from reusable verification strategies. Functional roles, applicable analyses, measurement objectives, structural requirements, and observed revision effects are retained.

This representation supports experience transfer between circuits that share compatible verification procedures despite differences in topology and interface naming.

\subsubsection{Verification Path Signatures.}

The verification-logic graph organizes semantic relationships among verification objectives, applicable analyses, interface roles, environmental requirements, measurement targets, and diagnostic context.

A verification path is represented by an ordered token sequence
\begin{equation}
\sigma=
(z_1,z_2,\ldots,z_L),
\label{eq:app_path_signature}
\end{equation}
where each token denotes a normalized verification-related entity, role, condition, or relation.

Each signature additionally maintains its path type and query importance weight. The normalized representation provides a common semantic vocabulary for comparing current and historical verification procedures.

Path retrieval combines token overlap, ordering consistency, and verification-specific compatibility. Circuit-class information constitutes one similarity component rather than a requirement that source and target circuits belong to the same category.

\subsubsection{Token Overlap and Path Ordering.}

Given two signatures $\sigma$ and $\sigma^i$, let $n_{\sigma}(z)$ denote the occurrence count of token $z$.

Important tokens associated with KPIs, simulation, stimuli, loading, measurement, and diagnostic objectives receive increased weight. Their weighted token counts are
\begin{equation}
\widetilde{n}_{\sigma}(z)
=
w(z)n_{\sigma}(z),
\end{equation}
where $w(z)=2$ for designated important tokens and $w(z)=1$ otherwise.

The weighted Jaccard similarity is
\begin{equation}
S_{\mathrm{token}}=
\frac{
\displaystyle\sum_z
\min\left(
\widetilde{n}_{\sigma}(z),
\widetilde{n}_{\sigma^i}(z)
\right)
}{
\displaystyle\sum_z
\max\left(
\widetilde{n}_{\sigma}(z),
\widetilde{n}_{\sigma^i}(z)
\right)
},
\label{eq:app_weighted_jaccard}
\end{equation}
with zero similarity assigned when the denominator is zero.

Path ordering is evaluated using the normalized longest common subsequence
\begin{equation}
S_{\mathrm{order}}
=
\frac{
\operatorname{LCS}(\sigma,\sigma^i)
}{
\max(|\sigma|,|\sigma^i|)
},
\label{eq:app_lcs}
\end{equation}
where $\operatorname{LCS}$ denotes the length of the longest common subsequence. Empty signatures receive zero ordering similarity.

These two components characterize semantic overlap and the ordering consistency of verification procedures.

\subsubsection{Multi-dimensional Path Similarity.}

The similarity vector in Eq.~\eqref{eq:retrieval_score} contains nine components,
\begin{equation}
\boldsymbol{\phi}_i=
\left(
\phi_{i,1},\ldots,\phi_{i,9}
\right)^{\top},
\end{equation}
corresponding to token overlap, path ordering, circuit class, port roles, KPI semantics, proxy requirements, failure and action context, curriculum level, and physical constraints.

The first two components follow Eqs.~\eqref{eq:app_weighted_jaccard} and~\eqref{eq:app_lcs}. The remaining components characterize semantic overlap over the corresponding token families and curriculum context.

For the token-family components, let $\mathcal{Z}_j(\sigma)$ denote the subset of signature tokens associated with semantic dimension $j$. Their overlap is evaluated through
\begin{equation}
J_j(\sigma,\sigma^i)
=
\frac{
|\mathcal{Z}_j(\sigma)
\cap\mathcal{Z}_j(\sigma^i)|
}{
|\mathcal{Z}_j(\sigma)
\cup\mathcal{Z}_j(\sigma^i)|
},
\end{equation}
with zero assigned to an empty union.

The curriculum component assigns a similarity of $1$ to matching explicit curriculum levels and $0.35$ to differing explicit levels. When an explicit comparison is unavailable but the historical curriculum level is known, a compatibility value of $0.45$ is used.

Table~\ref{tab:retrieval_weights} reports the unnormalized similarity weights for the different experience categories.

\begin{table*}[t]
\centering
\small
\begin{tabular}{@{}lccccc@{}}
\toprule
\textbf{Similarity component}
& \textbf{Default}
& \textbf{Syntax}
& \textbf{Measurement}
& \textbf{Topology}
& \textbf{Repair policy} \\
\midrule
Token overlap
& 0.12 & 0.12 & 0.12 & 0.12 & 0.12 \\
Path ordering
& 0.06 & 0.06 & 0.06 & 0.06 & 0.06 \\
Circuit class
& 0.10 & 0.10 & 0.10 & 0.10 & 0.10 \\
Port roles
& 0.14 & 0.06 & 0.18 & 0.28 & 0.10 \\
KPI semantics
& 0.14 & 0.08 & 0.28 & 0.12 & 0.14 \\
Proxy requirements
& 0.10 & 0.04 & 0.08 & 0.22 & 0.10 \\
Failure and action context
& 0.18 & 0.34 & 0.12 & 0.06 & 0.30 \\
Curriculum level
& 0.08 & 0.08 & 0.12 & 0.08 & 0.16 \\
Physical constraints
& 0.08 & 0.16 & 0.08 & 0.18 & 0.08 \\
\bottomrule
\end{tabular}
\caption{Unnormalized path similarity weights for different historical experience categories. Each column is normalized before retrieval score computation.}
\label{tab:retrieval_weights}
\end{table*}

For an experience belonging to category $e$, its normalized similarity weights are
\begin{equation}
w_{i,j}
=
\frac{
v_{e,j}
}{
\displaystyle\sum_{\ell=1}^{9}v_{e,\ell}
},
\label{eq:app_weight_normalization}
\end{equation}
where $v_{e,j}$ denotes the corresponding entry in Table~\ref{tab:retrieval_weights}.

The query importance adjustment is
\begin{equation}
\omega_\sigma
=
\sqrt{\max(w_\sigma,0.1)},
\end{equation}
where $w_\sigma$ is the query path weight.

The path-type matching bonus is
\begin{equation}
b_{\mathrm{type}}
=
0.04\mathbb{I}
\left[
\operatorname{Type}(\sigma)
=
\operatorname{Type}(\sigma^i)
\right].
\end{equation}

The resulting retrieval score follows Eq.~\eqref{eq:retrieval_score}.

Syntax experience emphasizes failure context and physical constraints, measurement experience emphasizes KPI semantics and interface roles, topology experience emphasizes role compatibility and environmental requirements, and repair-policy experience emphasizes diagnostic and curriculum context.

\subsubsection{Retrieval Ranking and Diversity.}

Historical experiences are ranked by their path similarity scores and deduplicated according to source circuit and historical path identity.

The initial similarity threshold is $\theta=0.32$, and the retrieval limit is $k=4$.

When fewer than four experiences satisfy the initial retrieval conditions, the threshold is relaxed according to
\begin{equation}
\theta_{\mathrm{fallback}}
=
\max
\left(
0.15,
\min(0.55\theta,\theta-0.06)
\right).
\label{eq:app_fallback_threshold}
\end{equation}

With $\theta=0.32$, the fallback threshold is $0.176$. The fallback retrieval considers up to 16 candidates before selecting the final four experiences.

The candidate pool is diversified across KPI families when initial matches are insufficient. The retrieved experiences subsequently undergo applicability and safety checks.

\subsubsection{Structural Applicability Assessment.}

The safety gate evaluates whether retrieved experiences can be instantiated under the target Graph IR and verification context.

The structural compatibility score is
\begin{equation}
\begin{aligned}
S_{\mathrm{struct}}={}&
0.26S_{\mathrm{ret}}
+0.20S_{\mathrm{token}}
+0.16S_{\mathrm{order}}\\
&+0.18S_{\mathrm{role}}
+0.14S_{\mathrm{KPI}}
+0.06S_{\mathrm{class}},
\end{aligned}
\label{eq:app_structural_similarity}
\end{equation}
where $S_{\mathrm{ret}}$ is the retrieval score and the remaining terms denote their corresponding similarity components.

The path signatures must satisfy Graph IR provenance and path-type compatibility. A strong structural match requires
\begin{equation}
S_{\mathrm{struct}}\geq0.48,
\qquad
\max(S_{\mathrm{role}},S_{\mathrm{KPI}})
\geq0.25.
\end{equation}

A structural score of at least $0.34$ that does not satisfy the strong-match conditions is treated as weak compatibility. Insufficient structural matches are blocked.

The overall applicability assessment further incorporates interface roles, KPI and proxy requirements, failure context, physical constraints, and individual gate outcomes.

Let $n_{+}$ and $n_{-}$ denote the numbers of passed and failed gate checks. The applicability score is
\begin{equation}
\begin{aligned}
A_i=\operatorname{clip}_{[0,1]}\big(
&0.28S_{\mathrm{ret}}
+0.20S_{\mathrm{role}}\\
&+0.18S_{\mathrm{KPI}}
+0.12S_{\mathrm{proxy}}\\
&+0.10S_{\mathrm{failure}}
+0.07S_{\mathrm{physical}}\\
&+\min(0.18,0.03n_{+})\\
&-\min(0.45,0.12n_{-})
\big).
\end{aligned}
\label{eq:app_applicability}
\end{equation}

High applicability requires $A_i\geq0.72$ together with complete role binding and KPI alignment. Medium applicability requires $A_i\geq0.46$ together with complete role binding. The remaining experiences receive low applicability.

\subsubsection{Historical Benefit Assessment.}

The historical outcome information is used after path similarity retrieval to assess the potential benefit of transferring a retrieved experience.

The benefit estimate combines target applicability with historical reward, coverage, frontier evidence, and information gain:
\begin{equation}
\begin{aligned}
B_i=\operatorname{clip}_{[0,1]}\big(
&0.30A_i
+0.22r_i^{\mathrm{hist}}\\
&+0.24\rho_i^{\mathrm{hist}}
+0.12f_i^{\mathrm{hist}}\\
&+0.12I_i^{\mathrm{hist}}
+b_i^{\mathrm{hist}}
\big),
\end{aligned}
\label{eq:app_transfer_benefit}
\end{equation}
where $r_i^{\mathrm{hist}}$ is the historical reward clipped to $[0,1]$, $\rho_i^{\mathrm{hist}}$ is the historical coverage value clipped to $[0,1.2]$, $f_i^{\mathrm{hist}}$ is the number of recorded frontier evidence items capped at three and normalized by three, and $I_i^{\mathrm{hist}}$ is the historical information gain clipped to $[0,1]$.

The auxiliary adjustment $b_i^{\mathrm{hist}}$ incorporates final TB confirmation, historical simulation validity, failure status, frontier-only evidence, and external observability conditions. The corresponding adjustments are summarized in Table~\ref{tab:transfer_benefit_adjustments}.

\begin{table}[t]
\centering
\small
\begin{tabularx}{\columnwidth}{@{}X c@{}}
\toprule
\textbf{Historical condition}
& \textbf{Adjustment} \\
\midrule
Confirmed final TB evidence & $+0.08$ \\
Recorded simulation validity satisfied & $+0.08$ \\
Recorded simulation validity failed & $-0.15$ \\
No recorded failure or unknown failure status & $+0.04$ \\
Identified failure class & $-0.06$ \\
Frontier-only topology evidence & $-0.10$ \\
External observability limitation for topology or repair guidance & $-0.22$ \\
\bottomrule
\end{tabularx}
\caption{Auxiliary adjustments in the historical transfer benefit estimate.}
\label{tab:transfer_benefit_adjustments}
\end{table}

The resulting benefit-related policy is
\begin{equation}
\operatorname{Policy}(B_i)=
\begin{cases}
\mathrm{Promote}, & B_i\geq0.70,\\
\mathrm{SoftPrior}, & 0.42\leq B_i<0.70,\\
\mathrm{DiagnosticOnly}, & B_i<0.42.
\end{cases}
\label{eq:app_benefit_policy}
\end{equation}

The benefit score is a heuristic estimate used to guide prior injection. The actual effect of a transferred revision is established through subsequent simulator feedback.

\subsubsection{Negative Transfer Risk and Safety Gating.}

Negative transfer risk is assessed using previously recorded adverse transfer conditions, structural applicability, gate outcomes, historical information gain, frontier evidence, and external observability limitations.

Table~\ref{tab:transfer_risk} summarizes the principal risk increments.

\begin{table}[t]
\centering
\small
\begin{tabularx}{\columnwidth}{@{}X c@{}}
\toprule
\textbf{Risk condition}
& \textbf{Increment} \\
\midrule
Matched negative transfer record & 0.35 \\
Low structural applicability & 0.25 \\
Diagnostic-only benefit estimate & 0.18 \\
Failed gate checks & $\min(0.22,0.06n_{-})$ \\
Frontier-only topology evidence & 0.18 \\
External observability limitation & 0.28 \\
Low historical information gain for non-syntax experience & 0.08 \\
\bottomrule
\end{tabularx}
\caption{Principal conditions contributing to negative transfer risk.}
\label{tab:transfer_risk}
\end{table}

The accumulated risk score is bounded by one. A matched negative transfer condition or a risk score of at least $0.72$ can block the corresponding transfer strategy. Topology-related experience with a risk score of at least $0.46$ can be downgraded to restricted measurement or repair guidance.

The final transfer permission combines these risk assessments with experience-specific structural and verification constraints, as summarized in Table~\ref{tab:transfer_permissions}.

\begin{table}[t]
\centering
\small
\begin{tabularx}{\columnwidth}{@{}l X@{}}
\toprule
\textbf{Permission}
& \textbf{Transfer scope} \\
\midrule
Allow
& Compatible role-level revision strategies and applicable verification guidance. \\

Downgrade
& Restricted measurement, syntax, repair, or diagnostic guidance according to the remaining compatible information. \\

Block
& Exclusion of conflicting or insufficiently supported transfer strategies. \\
\bottomrule
\end{tabularx}
\caption{Transfer permissions and their corresponding prior scopes.}
\label{tab:transfer_permissions}
\end{table}

The transfer decision and adaptation follow Eq.~\eqref{eq:safety_gate}. Adapted experiences provide role-level guidance that is instantiated against the target Graph IR, with circuit identifiers and numerical configurations determined for the target circuit.

Historical priors are prepared after circuit grounding and combined with the evolving local trajectory context during generation. Compatible priors guide revision decisions, while simulator-induced transitions provide evidence of their actual effects.


\subsection{Benchmark Inventory and Data Isolation}
\label{app:benchmark}

\subsubsection{Benchmark Composition.}

The benchmark contains 38 distinct analog circuits spanning eight categories. It combines the original collection of 30 circuits with eight additional benchmark cases from the IEEE P2427 analogue benchmark collection.

The original collection contains ten LDOs, ten BGRs, and ten OPAMPs. Two circuits from each original category are selected for initial historical experience construction, while the remaining 24 circuits are assigned to evaluation.

The eight additional benchmark cases are exclusively assigned to target evaluation, yielding six initial historical circuits and 32 target circuits.

Table~\ref{tab:expanded_benchmark_inventory} presents the benchmark composition and data split.

\begin{table*}[t]
\centering
\small
\begin{tabular}{@{}llcccc@{}}
\toprule
\textbf{Source}
& \textbf{Circuit category}
& \textbf{Historical}
& \textbf{Target}
& \textbf{Total}
& \textbf{Core KPIs per target} \\
\midrule
Original collection
& LDO & 2 & 8 & 10 & 5 \\
Original collection
& BGR & 2 & 8 & 10 & 4 \\
Original collection
& OPAMP & 2 & 8 & 10 & 5 \\
\midrule
Infineon AMS v3.0
& LDO & 0 & 1 & 1 & 5 \\
Infineon AMS v3.0
& BANDGAP & 0 & 1 & 1 & 4 \\
Infineon AMS v3.0
& PLL & 0 & 1 & 1 & 11 \\
\midrule
ITC 2017 AMS v2.2
& POR & 0 & 1 & 1 & 10 \\
ITC 2017 AMS v2.2
& OPAMP & 0 & 1 & 1 & 5 \\
ITC 2017 AMS v2.2
& COMP & 0 & 1 & 1 & 11 \\
ITC 2017 AMS v2.2
& OSC & 0 & 1 & 1 & 11 \\
ITC 2017 AMS v2.2
& DAC8B & 0 & 1 & 1 & 11 \\
\midrule
\textbf{Total}
& & \textbf{6} & \textbf{32} & \textbf{38} & \\
\bottomrule
\end{tabular}
\caption{Composition of the analog circuit benchmark and its historical and target splits. BANDGAP and BGR belong to the same circuit category.}
\label{tab:expanded_benchmark_inventory}
\end{table*}

The eight categories cover low-dropout voltage regulation, bandgap voltage references, operational amplification, phase-locked loops, power-on reset, comparison, oscillation, and digital-to-analog conversion.

These circuit functions introduce diverse interface roles, excitation conditions, loading requirements, analysis configurations, and measurement objectives.

\subsubsection{Structural Characteristics.}

Table~\ref{tab:benchmark_statistics} reports the structural statistics of the original 30 circuits.

Device counts are obtained after recursively resolving locally defined circuit hierarchies. Explicit external device-layer cells are retained as single logical primitives, consistent with the Graph IR construction.

\begin{table}[t]
\centering
\small
\setlength{\tabcolsep}{3pt}
\begin{tabular}{@{}lcccccc@{}}
\toprule
\textbf{Cat.}
& \textbf{Num.}
& \textbf{Dev.}
& \textbf{MOS}
& \textbf{Pass.}
& \textbf{Depth}
& \textbf{Ports} \\
\midrule
LDO
& 10 & 15--41 & 11--38 & 3--14 & 2--3 & 3--6 \\
BGR
& 10 & 14--31 & 8--24 & 1--9 & 2--3 & 3--4 \\
OPAMP
& 10 & 14--49 & 7--49 & 0--9 & 2--3 & 5--9 \\
\midrule
All
& 30 & 14--49 & 7--49 & 0--14 & 2--3 & 3--9 \\
\bottomrule
\end{tabular}
\caption{Structural statistics of the original 30-circuit collection. Dev. denotes resolved logical devices, and Pass. denotes passive components.}
\label{tab:benchmark_statistics}
\end{table}

All 30 original circuits contain explicit hierarchy, with hierarchy depths ranging from two to three and resolved logical-device counts ranging from 14 to 49.

The collection contains 30 distinct structural count profiles and 14 distinct ordered top-level interface signatures. The numbers of MOS devices, passive elements, and external ports vary across circuits.

The eight additional benchmark circuits extend this collection with further functional categories and verification procedures.

\subsubsection{Core KPI Specifications.}

The core KPI sets are predefined according to the functional and performance characteristics of each circuit category and shared across all generation methods.

Circuits belonging to the same category use the same core KPI specification. The three original categories retain their original verification objectives, including the additional LDO, BANDGAP, and OPAMP cases.

The five additional categories introduce verification objectives associated with frequency behavior, startup characteristics, digital switching, timing response, and conversion accuracy.

Table~\ref{tab:core_kpis_complete} presents the complete core KPI specification.

\begin{table*}[t]
\centering
\small
\setlength{\tabcolsep}{5pt}
\renewcommand{\arraystretch}{1.15}
\begin{tabularx}{\textwidth}{@{}l X c c c@{}}
\toprule
\textbf{Category}
& \textbf{Core KPIs}
& \textbf{Targets}
& \textbf{KPIs/Target}
& \textbf{Total} \\
\midrule

LDO
& DC operating point, power consumption, output voltage, line regulation, load regulation.
& 9 & 5 & 45 \\

\midrule

BGR
& DC operating point, power consumption, reference voltage, line regulation.
& 9 & 4 & 36 \\

\midrule

OPAMP
& DC operating point, power consumption, DC gain, unity-gain bandwidth, phase margin.
& 9 & 5 & 45 \\

\midrule

PLL
& Power consumption, locked output frequency, lock acquisition time, steady-state phase error, reference tracking range, relock time, output duty cycle, output voltage swing, output rise time, output fall time, RMS period variation.
& 1 & 11 & 11 \\

\midrule

POR
& Steady-state power consumption, peak startup current, startup energy, reset release voltage, reset pulse width, asserted output voltage, deasserted output voltage, reset release transition time, supply ramp-rate operating range, minimum rearm time.
& 1 & 10 & 10 \\

\midrule

COMP
& DC operating point, power consumption, input offset voltage, input hysteresis, output high voltage, output low voltage, low-to-high propagation delay, high-to-low propagation delay, output rise time, output fall time, input common-mode range.
& 1 & 11 & 11 \\

\midrule

OSC
& Power consumption, oscillation frequency, startup time, output voltage swing, output duty cycle, output rise time, output fall time, RMS period variation, supply frequency sensitivity, frequency temperature coefficient, load frequency sensitivity.
& 1 & 11 & 11 \\

\midrule

DAC8B
& Power consumption, offset error, gain error, integral nonlinearity, differential nonlinearity, settling time, glitch impulse area, RMS output noise, supply sensitivity, output temperature drift, output load sensitivity.
& 1 & 11 & 11 \\

\midrule
\textbf{Total}
& & \textbf{32} & & \textbf{180} \\
\bottomrule
\end{tabularx}
\caption{Complete core KPI specifications for the eight circuit categories. The 32 target circuits contain 180 required verification objectives.}
\label{tab:core_kpis_complete}
\end{table*}

Let $\mathcal{Q}_c$ denote the required KPI set for circuit category $c$. For each target circuit $i$, its required verification set is $\mathcal{Q}_i=\mathcal{Q}_{c(i)}$, where $c(i)$ denotes its category.

The total number of required verification objectives is
\begin{equation}
\begin{aligned}
N_{\mathrm{core}}
&=
\sum_{i=1}^{32}|\mathcal{Q}_i|\\
&=
9(5+4+5)+4\times11+10\\
&=180.
\end{aligned}
\label{eq:app_total_core_kpis}
\end{equation}

The average number of required KPIs per target circuit is $5.625$.

\subsubsection{Verification Objectives of the Additional Categories.}

The additional circuit categories extend the required verification objectives beyond conventional DC and small-signal characterization.

\textbf{PLL.}
The phase-locked loop is characterized through its locking behavior, frequency tracking, dynamic response, and output waveform quality. Locked output frequency and steady-state phase error are measured after the locking condition has been established. Lock acquisition time characterizes the initial transition toward the locked state, while relock time characterizes recovery following a reference-frequency change. Reference tracking range is determined by varying the reference frequency and identifying the range over which the required tracking behavior is maintained.

Output duty cycle, voltage swing, rise time, and fall time characterize the output waveform. RMS period variation measures the variation of successive output periods over the evaluated steady-state interval.

\textbf{POR.}
The power-on reset circuit is characterized under supply startup and power-cycle conditions. Peak startup current and startup energy describe the electrical cost of initialization. Reset release voltage and pulse width characterize the reset activation and release behavior.

The asserted and deasserted output voltages describe the two reset states, while the release transition time characterizes the transition between them. Supply ramp-rate operating range evaluates reset behavior under different supply startup rates. Minimum rearm time measures the shortest evaluated power-off interval that permits a subsequent valid reset event.

\textbf{COMP.}
Comparator characterization covers operating-point behavior, power consumption, static decision accuracy, output levels, and dynamic response.

Input offset voltage is determined from the input condition associated with the switching decision. Input hysteresis characterizes the difference between switching conditions under opposite input sweep directions.

The high and low output voltages characterize output states. Propagation delays measure the timing relationship between input transitions and the corresponding output transitions, while rise and fall times characterize output transition behavior. Input common-mode range evaluates the input operating conditions under which the comparator maintains valid decision behavior.

\textbf{OSC.}
Oscillator characterization covers startup, periodic steady-state behavior, waveform quality, and environmental sensitivity.

Oscillation frequency and RMS period variation are obtained from successive waveform periods after startup. Startup time characterizes the emergence of sustained oscillation. Duty cycle, voltage swing, rise time, and fall time describe the output waveform.

Supply frequency sensitivity, frequency temperature coefficient, and load frequency sensitivity characterize changes in oscillation frequency under variations in supply voltage, temperature, and output loading.

For both PLL and OSC, period variation describes the observed variation in the simulated waveform. It does not imply a complete characterization of stochastic jitter unless the corresponding noise mechanism is included in the simulation.

\textbf{DAC8B.}
The eight-bit digital-to-analog converter is characterized through its static conversion accuracy, dynamic conversion response, output noise, and environmental sensitivity.

Offset and gain errors characterize deviations from the specified reference transfer characteristic. Integral nonlinearity and differential nonlinearity characterize transfer-curve deviations and adjacent-code step deviations, respectively. The static transfer characteristic is evaluated over the complete set of 256 input codes.

Settling time and glitch impulse area characterize the output response to input-code transitions. RMS output noise is evaluated over the relevant measurement bandwidth. Supply sensitivity, output temperature drift, and output load sensitivity characterize changes in the conversion output under varying external conditions.

\subsubsection{Autonomous Additional KPI Discovery.}

The predefined core KPI sets establish the required verification objectives. Beyond these objectives, the generation agent may identify additional circuit-relevant KPIs from the Graph IR, verification context, and simulator feedback.

The additional KPI space is open to autonomous exploration. For example, an OPAMP TB may additionally characterize slew rate, output swing, settling time, common-mode rejection ratio, or power supply rejection ratio when the corresponding verification procedures are applicable.

Additional KPIs are credited only when their measurement objectives are relevant to the target circuit and their analyses, operating conditions, measurement expressions, numerical results, and physical validity satisfy the evaluation criteria.

This organization allows the framework to pursue both required verification completeness and broader circuit characterization.

\subsubsection{Frozen Historical Repository.}

The initial historical repository is constructed exclusively from the six designated historical circuits.

Under frozen history, the repository remains fixed throughout evaluation. The 32 target circuits are evaluated using the same initial historical knowledge.

Target-circuit netlists, generated Graph IRs, TBs, simulator outputs, verification results, and generation trajectories do not update the frozen repository.

This setting establishes the controlled protocol used for the main comparison and stage-level ablation experiments.

\subsubsection{Growing Historical Repository.}

The growing-history setting starts from the same six historical circuits and extends the repository during sequential target evaluation.

Let $\mathcal{D}_{\mathrm{H}}$ and $\mathcal{D}_{\mathrm{T}}$ denote the initial historical and target circuit sets, respectively, with
\begin{equation}
|\mathcal{D}_{\mathrm{H}}|=6,
\qquad
|\mathcal{D}_{\mathrm{T}}|=32,
\end{equation}
and
\begin{equation}
\mathcal{D}_{\mathrm{H}}
\cap
\mathcal{D}_{\mathrm{T}}
=
\varnothing.
\end{equation}

The target circuits are processed in randomized order. Let $\pi$ denote the target ordering and $\mathcal{M}_j$ the repository available before evaluating the $j$-th target circuit.

After the generation and offline evaluation of circuit $\pi(j)$, its completed trajectory is incorporated according to
\begin{equation}
\mathcal{M}_{j+1}
=
\mathcal{M}_j
\cup
\operatorname{Extract}
\left(
\tau_{\pi(j)}
\right).
\label{eq:app_growing_history}
\end{equation}

The extracted experience becomes available to subsequent target circuits after the corresponding task has been scored.

The growing-history experiment measures the effect of sequential experience accumulation, while the frozen-history experiment measures transfer from a fixed initial repository.


\subsection{Detailed Evaluation Protocol}
\label{app:evaluation_protocol}

\subsubsection{Independent Offline Evaluation.}

All generated TBs are evaluated using a fixed offline protocol shared across generation methods and LLM backends.

The evaluator uses the predefined core verification requirements, final generated TB, HSPICE execution status, simulation reports, numerical measurements, and relevant waveform evidence.

The offline evaluation is independent of the generated Graph IR, internal rewards, historical repository, retrieved priors, and accumulated search frontier.

\subsubsection{Simulation Validity.}

The three cumulative simulation validity criteria are defined as follows.

\textbf{Sim-Eval0 (SE0).}
The TB is syntactically valid and all specified simulations complete successfully without fatal errors or timeout.

\textbf{Sim-Eval1 (SE1).}
In addition to SE0, every emitted measurement statement returns a finite and well-defined numerical value.

\textbf{Sim-Eval2 (SE2).}
In addition to SE1, the resulting measurements and circuit behavior satisfy the physical validity conditions applicable to the target circuit.

The three validity indicators satisfy
\begin{equation}
\mathrm{SE}_2(\mathcal{T})
\leq
\mathrm{SE}_1(\mathcal{T})
\leq
\mathrm{SE}_0(\mathcal{T}).
\label{eq:app_se_relation}
\end{equation}

The joint validity gate is
\begin{equation}
g(\mathcal{T})
=
\prod_{j=0}^{2}
\mathrm{SE}_j(\mathcal{T}).
\label{eq:app_validity_gate}
\end{equation}

The resulting gate equals one only when all three simulation validity criteria are satisfied.

\subsubsection{Verified KPI Determination.}

A KPI is considered verified when its measurement satisfies the applicable verification conditions.

The evaluator examines the following aspects of each verification objective:

\begin{itemize}
    \item Applicable simulation analysis and its configuration.
    \item Circuit operating conditions.
    \item Excitation, bias, and loading configurations.
    \item Measurement targets, interface bindings, and measurement expressions.
    \item Numerical validity of the measurement results.
    \item Physical consistency of the measured quantities and corresponding circuit behavior.
\end{itemize}

Let $\operatorname{ContractValid}(q,\mathcal{T})$ denote the joint outcome of the applicable KPI-specific checks.

The verified required KPI set is
\begin{equation}
\mathcal{F}(\mathcal{T})
=
\left\{
q\in\mathcal{Q}
\mid
\operatorname{ContractValid}(q,\mathcal{T})=1
\right\}.
\label{eq:app_verified_kpis}
\end{equation}

Let $\mathcal{D}(\mathcal{T})$ denote the set of additional KPI objectives proposed and measured by the generated TB, and let $\operatorname{Relevant}(q,\mathcal{N})$ indicate whether the objective is relevant to the target circuit.

The verified additional KPI set is
\begin{equation}
\begin{aligned}
\mathcal{F}_{\mathrm{extra}}(\mathcal{T})
=\big\{
&q\in\mathcal{D}(\mathcal{T})\setminus\mathcal{Q}
\mid\\
&\operatorname{Relevant}(q,\mathcal{N})=1,\\
&\operatorname{ContractValid}(q,\mathcal{T})=1
\big\}.
\end{aligned}
\label{eq:app_extra_kpis}
\end{equation}

Canonical KPI identifiers are used to remove duplicate measurements and synonymous KPI names. Additional measurements of an already verified KPI do not increase the number of distinct verified objectives.

The same validity and relevance criteria apply to additional KPIs discovered by all generation methods.

\subsubsection{KPI-level Evaluation Metrics.}

Following Eq.~\eqref{eq:evaluation_metrics}, Verified KPI Coverage is defined as
\begin{equation}
\mathrm{VKC}(\mathcal{T})
=
g(\mathcal{T})
\frac{
|\mathcal{F}(\mathcal{T})|
}{
|\mathcal{Q}|
}.
\label{eq:app_vkc}
\end{equation}

Verification Breadth Score is defined as
\begin{equation}
\mathrm{VBS}(\mathcal{T})
=
g(\mathcal{T})
\frac{
|\mathcal{F}(\mathcal{T})|
+
|\mathcal{F}_{\mathrm{extra}}(\mathcal{T})|
}{
|\mathcal{Q}|
}.
\label{eq:app_vbs}
\end{equation}

VKC measures completion of the required verification objectives and is bounded by one. VBS additionally credits autonomously discovered and correctly verified circuit-relevant KPIs.

Since additional verified KPIs increase the numerator while the required KPI count remains fixed, VBS may exceed one.

Both metrics vanish whenever any simulation validity criterion fails.

For example, a valid TB that correctly verifies four out of five required KPIs and two additional KPIs obtains
\begin{equation}
\mathrm{VKC}
=
\frac{4}{5}
=
80\%,
\end{equation}
and
\begin{equation}
\mathrm{VBS}
=
\frac{4+2}{5}
=
120\%.
\end{equation}

If the same TB fails any simulation validity criterion, both scores become zero.

\subsubsection{Result Aggregation.}

For the expanded benchmark, all circuit-level metrics are aggregated by equally weighting the 32 target circuits. Let $m_i$ denote the VKC, VBS, or simulation validity indicator of circuit $i$. The aggregate metric is defined as
\begin{equation}
\operatorname{Agg}(m)
=
\frac{1}{32}
\sum_{i=1}^{32}m_i.
\label{eq:app_metric_aggregation}
\end{equation}

This macro-averaging scheme assigns equal importance to each target circuit regardless of its number of required KPIs.

For the supplementary experiments on the original 24-circuit benchmark, we retain the original KPI-weighted aggregation protocol for VKC and VBS:
\begin{equation}
\operatorname{Agg}_{\mathrm{KPI}}(m)
=
\frac{
\displaystyle\sum_{i=1}^{24}
|\mathcal{Q}_i|m_i
}{
\displaystyle\sum_{i=1}^{24}
|\mathcal{Q}_i|
}.
\label{eq:app_kpi_aggregation}
\end{equation}

The corresponding category weights for LDO, BGR, and OPAMP are $5/14$, $4/14$, and $5/14$, respectively. Simulation validity rates are computed as the proportions of circuits satisfying the corresponding validity criteria.

\subsubsection{Repeated Runs and Statistical Reporting.}

For each method, LLM backend, and call budget, the expanded-benchmark experiments contain five independent evaluation runs.

Let $M_r$ denote the aggregated VKC or VBS obtained in run $r$. The reported mean is
\begin{equation}
\mu_M
=
\frac{1}{5}
\sum_{r=1}^{5}M_r.
\label{eq:app_run_mean}
\end{equation}

The experimental tables and error bars report the mean and standard deviation of the corresponding scores over the five evaluation runs.

Backend-averaged summaries equally weight the three backend means:
\begin{equation}
\mu_{\mathrm{backend}}
=
\frac{1}{3}
\sum_{b=1}^{3}\mu_b.
\label{eq:app_backend_mean}
\end{equation}

Backend-specific standard deviations describe variation across repeated evaluation runs. The reported comparisons characterize empirical performance differences and observed run-to-run variation.

\subsubsection{Original Single Run and Best@5 Protocols.}

The original 24-circuit experiments additionally report Single Run, Avg@5, and Best@5.

Single Run reports the first trial. Avg@5 reports the arithmetic mean over five independent trials.

For Best@5, one actual trial is selected for each circuit by lexicographically prioritizing the attained validity tier, VKC, and VBS:
\begin{equation}
\operatorname{ValidityTier}
\succ
\mathrm{VKC}
\succ
\mathrm{VBS}.
\label{eq:app_best_selection}
\end{equation}

Ties are resolved according to the predefined trial order. All reported metrics for a selected circuit are obtained from the same TB.

Best@5 characterizes attainable verification performance under post hoc selection, whereas Avg@5 describes average empirical performance.

The expanded-benchmark experiments use mean and standard deviation as their primary statistical reporting protocol.


\subsection{Baseline and Ablation Implementations}
\label{app:baseline_implementation}

\subsubsection{Independent Baselines.}

\textbf{Interactive LLM.}
The generation agent receives the raw DUT netlist and verification requirements and generates a complete TB. Subsequent interactions provide the current TB and simulator logs for iterative revision.

\textbf{AnalogTester.}
The template-guided baseline selects and instantiates predefined simulation schemes according to the target circuit and verification requirements. Its official template core is adapted and tuned while retaining the original simulation settings. Subsequent refinement uses simulator feedback.

\textbf{ReAct.}
The generation process is organized into alternating reasoning, action, and observation steps. The agent determines a verification or repair action, generates the corresponding TB, receives simulator observations, and selects the next action.

\textbf{AnalogVerifier.}
The neuro-symbolic baseline organizes analog verification through task decomposition, dependency-aware scheduling, numerical grounding, and closed-loop repair.

The independent comparisons use common target circuits, verification requirements, model configurations, simulator settings, interaction budgets, and offline evaluation criteria.

\subsubsection{Matched Information and Feedback Controls.}

The matched controls examine the contribution of shared circuit representations and structured simulator observations under different generation strategies.

\textbf{Interactive + IR.}
Interactive LLM receives the verification-oriented Graph IR as additional circuit context while retaining its iterative revision strategy.

\textbf{Interactive + IR + SF.}
Interactive LLM receives both the Graph IR and structured feedback derived deterministically from simulator logs.

\textbf{ReAct + IR.}
ReAct receives the shared Graph IR while retaining its reasoning and action organization.

\textbf{ReAct + IR + SF.}
ReAct receives both the Graph IR and structured simulator feedback.

These controls provide the corresponding generation strategies with circuit semantics and structured simulator observations. Their revision policies remain distinct from the proposed framework's accumulated frontier and historical decision reuse mechanisms.

\subsubsection{Stage-level Ablations.}

Three variants are constructed to assess the contributions of the three framework stages.

\textbf{Variant 1.}
Hierarchical Circuit Grounding is removed. The generation agent operates on the raw DUT netlist rather than the verification-oriented Graph IR. The remaining mechanisms are retained wherever their required inputs remain available. Historical guidance is restricted to information compatible with the available target context.

\textbf{Variant 2.}
MDP-formulated TB Generation is removed while the Graph IR is retained. Generation is organized as iterative simulator-guided revision without the structured state and action representation, transition reward mechanism, or accumulated verified KPI frontier. Historical guidance is retained wherever it remains applicable.

\textbf{Variant 3.}
Trajectory-guided Self-evolution is removed while Hierarchical Circuit Grounding and MDP-formulated TB Generation are retained. Historical retrieval, safety-gated prior adaptation, and historical prior injection are disabled.

All variants use common target circuits, verification requirements, model configurations, simulator settings, interaction budgets, and offline evaluation criteria. Dependent mechanisms are adapted to the information available in each variant.


\subsection{Implementation Details and Reproducibility}
\label{app:implementation}

\subsubsection{LLM Backends and Simulation Environment.}

The main experiments employ Qwen3.7-Max, GPT-5.5 Instant, and Gemini 3.7 Flash as the LLM backends.

All generated analog TBs are simulated using HSPICE on a Linux server. The framework maintains structured artifacts for circuit representations, model interactions, simulator observations, search trajectories, and final verification outcomes.

Reward and retrieval settings remain fixed across circuits and backends.

\subsubsection{Interaction Budget.}

The expanded-benchmark experiments evaluate total budgets of $K=5$ and $K=10$ LLM calls per target circuit.

Hierarchical circuit grounding consumes one model call in the grounded generation pipeline. Historical path retrieval and prior preparation are performed deterministically without additional LLM calls.

For a grounded task, the remaining generation budget is at most $K-1$ LLM calls. Structural validation, simulator execution, structured observation extraction, frontier maintenance, and final TB reconciliation are performed separately from LLM-based generation.

Table~\ref{tab:implementation_parameters} summarizes the principal experimental configurations and implementation parameters.

\begin{table}[t]
\centering
\small
\begin{tabularx}{\columnwidth}{@{}X c@{}}
\toprule
\textbf{Configuration}
& \textbf{Value} \\
\midrule
Total benchmark circuits & 38 \\
Initial historical circuits & 6 \\
Target evaluation circuits & 32 \\
Circuit categories & 8 \\
Required target KPI objectives & 180 \\
LLM backends & 3 \\
Independent evaluation runs & 5 \\
Total LLM call budgets & 5, 10 \\
Curriculum levels & 6 \\
Coverage reward weight & 0.18 \\
Retrieval limit $k$ & 4 \\
Initial similarity threshold & 0.32 \\
Fallback similarity threshold & 0.176 \\
Fallback candidate limit & 16 \\
Path-type matching bonus & 0.04 \\
Structural compatibility threshold & 0.48 \\
Weak compatibility threshold & 0.34 \\
Role or KPI similarity threshold & 0.25 \\
High applicability threshold & 0.72 \\
Medium applicability threshold & 0.46 \\
Prior promotion threshold & 0.70 \\
Soft prior threshold & 0.42 \\
High transfer risk threshold & 0.72 \\
Topology downgrade risk threshold & 0.46 \\
\bottomrule
\end{tabularx}
\caption{Principal experimental configurations and implementation parameters.}
\label{tab:implementation_parameters}
\end{table}

The complete curriculum base rewards and principal reward adjustments are specified in Eq.~\eqref{eq:app_base_rewards} and Table~\ref{tab:reward_parameters}. The historical similarity weights are provided in Table~\ref{tab:retrieval_weights}.

\subsubsection{Implementation Artifacts.}

The framework maintains structured artifacts corresponding to its principal processing stages.

\textbf{Circuit grounding artifacts} contain parsed circuit structures, hierarchy relations, semantic hypotheses, consistency annotations, and the verification-oriented Graph IR.

\textbf{Generation artifacts} contain candidate TBs, simulator outputs, structured observations, revision decisions, internal rewards, candidate relationships, and frontier evidence.

\textbf{Historical experience artifacts} contain role-normalized path signatures, transition summaries, reusable verification strategies, retrieval scores, gate decisions, and adapted priors.

\textbf{Final evaluation artifacts} contain the delivered TB, simulation outputs, validity outcomes, and verified required and additional KPIs.

These artifacts preserve traceability between circuit semantics, generation decisions, simulator evidence, historical experience, and verification outcomes.

\subsubsection{Prompt and Code Availability.}

The stage-specific prompts, structured output formats, and verification instructions are embedded in the corresponding implementation modules.

The original supplementary package, \texttt{CodeandDataSupplement}, contains benchmark netlists, framework and baseline implementations, ablation variants, experimental configurations, and generated TBs.

The framework implementation organizes deterministic circuit processing, hierarchical semantic reasoning, simulator-guided sequential generation, historical path retrieval, and safety-gated prior adaptation.

Reproduction requires access to the corresponding LLM services, an HSPICE simulation environment, the benchmark netlists, the predefined core KPI specifications, the evaluation implementation, and the experimental run configurations.


\subsection{Additional Experimental Results}
\label{app:additional_results}

\subsubsection{Complete Matched-control Results.}

Table~\ref{tab:matched_controls_full} presents the numerical results underlying Fig.~\ref{fig:framework_analysis}.

The experiments use the expanded benchmark containing 32 target circuits and 180 required verification objectives, with three LLM backends and two call budgets.

\begin{table*}[t]
\centering
\small
\setlength{\tabcolsep}{4pt}
\begin{tabular}{@{}lcccccc@{}}
\toprule
\multirow{2}{*}{\textbf{Configuration}}
& \multicolumn{2}{c}{\textbf{Qwen}}
& \multicolumn{2}{c}{\textbf{GPT}}
& \multicolumn{2}{c}{\textbf{Gemini}} \\
\cmidrule(lr){2-3}
\cmidrule(lr){4-5}
\cmidrule(lr){6-7}
& VKC & VBS
& VKC & VBS
& VKC & VBS \\
\midrule

\multicolumn{7}{@{}l}{\textit{Five LLM Calls ($K=5$)}} \\

Interactive + IR
& $25.13\pm2.32$
& $30.88\pm2.60$
& $26.42\pm2.84$
& $34.04\pm1.97$
& $29.00\pm2.53$
& $35.25\pm1.47$ \\

Interactive + IR + SF
& $29.58\pm0.59$
& $37.50\pm1.28$
& $37.13\pm2.33$
& $41.04\pm1.11$
& $34.38\pm1.76$
& $43.75\pm2.29$ \\

ReAct + IR
& $27.75\pm1.42$
& $33.88\pm0.46$
& $30.96\pm0.60$
& $36.67\pm1.05$
& $30.00\pm1.11$
& $41.42\pm1.68$ \\

ReAct + IR + SF
& $31.00\pm2.01$
& $37.67\pm1.12$
& $34.75\pm3.32$
& $40.75\pm0.46$
& $33.88\pm0.48$
& $43.88\pm1.66$ \\

\midrule

Ours (Frozen)
& $75.31\pm1.56$
& $82.71\pm2.17$
& $79.34\pm2.27$
& $86.24\pm2.92$
& $74.62\pm2.68$
& $81.34\pm2.31$ \\

\textbf{Ours (Growing)}
& $\mathbf{79.21}\pm1.09$
& $\mathbf{86.08}\pm1.93$
& $\mathbf{84.46}\pm2.43$
& $\mathbf{88.71}\pm0.81$
& $\mathbf{77.33}\pm2.76$
& $\mathbf{87.29}\pm1.96$ \\

\midrule

\multicolumn{7}{@{}l}{\textit{Ten LLM Calls ($K=10$)}} \\

Interactive + IR
& $31.58\pm3.43$
& $37.71\pm1.19$
& $33.69\pm2.42$
& $40.35\pm1.71$
& $34.98\pm2.09$
& $41.29\pm2.01$ \\

Interactive + IR + SF
& $29.83\pm4.34$
& $35.50\pm8.35$
& $31.67\pm7.11$
& $43.00\pm7.85$
& $29.67\pm7.32$
& $39.00\pm9.63$ \\

ReAct + IR
& $31.63\pm2.48$
& $38.33\pm0.94$
& $35.46\pm1.48$
& $41.17\pm1.26$
& $34.21\pm1.84$
& $46.00\pm0.86$ \\

ReAct + IR + SF
& $41.00\pm7.25$
& $47.83\pm10.94$
& $42.00\pm5.92$
& $42.83\pm6.62$
& $40.00\pm6.19$
& $46.17\pm8.17$ \\

\midrule

Ours (Frozen)
& $76.21\pm1.40$
& $86.42\pm1.40$
& $81.21\pm2.77$
& $89.56\pm3.72$
& $77.33\pm3.68$
& $88.35\pm1.51$ \\

\textbf{Ours (Growing)}
& $\mathbf{84.46}\pm2.78$
& $\mathbf{88.08}\pm1.22$
& $\mathbf{89.17}\pm2.45$
& $\mathbf{91.00}\pm1.37$
& $\mathbf{85.67}\pm0.91$
& $\mathbf{92.79}\pm0.81$ \\

\bottomrule
\end{tabular}
\caption{Complete matched information and feedback results and experience accumulation results on the expanded benchmark. Values are reported as mean $\pm$ standard deviation over five independent runs (\%). IR and SF denote shared Graph IR and structured feedback, respectively.}
\label{tab:matched_controls_full}
\end{table*}

Under five calls, sharing the Graph IR increases the backend-averaged VKC of Interactive LLM from $3.11\%$ to $26.85\%$ and that of ReAct from $27.47\%$ to $29.57\%$. Structured feedback further increases their coverage to $33.70\%$ and $33.21\%$, respectively.

Under ten calls, the effect of structured feedback depends on the underlying revision strategy. ReAct with shared Graph IR and structured feedback achieves $41.00\%$ VKC, whereas Interactive LLM achieves $30.39\%$.

The proposed framework maintains substantially higher coverage and verification breadth under matched circuit representations and feedback. The results support the integration of explicit circuit semantics with structured sequential exploration, frontier evidence accumulation, and historical decision reuse.

\subsubsection{Backend-averaged Experimental Results.}

Table~\ref{tab:backend_averaged_results} summarizes the main and matched-control results after equally weighting the three LLM backend means.

\begin{table*}[t]
\centering
\small
\begin{tabular}{@{}lcccc@{}}
\toprule
\multirow{2}{*}{\textbf{Configuration}}
& \multicolumn{2}{c}{$K=5$}
& \multicolumn{2}{c}{$K=10$} \\
\cmidrule(lr){2-3}
\cmidrule(lr){4-5}
& VKC & VBS
& VKC & VBS \\
\midrule
Interactive LLM
& 3.11 & 6.55 & 18.08 & 24.35 \\
AnalogTester
& 12.55 & 15.67 & 19.73 & 26.12 \\
ReAct
& 27.47 & 33.27 & 32.00 & 39.24 \\
AnalogVerifier
& 33.74 & 39.06 & 37.59 & 43.45 \\
\midrule
Interactive + IR
& 26.85 & 33.39 & 33.42 & 39.78 \\
Interactive + IR + SF
& 33.70 & 40.76 & 30.39 & 39.17 \\
ReAct + IR
& 29.57 & 37.32 & 33.77 & 41.83 \\
ReAct + IR + SF
& 33.21 & 40.77 & 41.00 & 45.61 \\
\midrule
Ours (Frozen)
& 76.42 & 83.43 & 78.25 & 88.11 \\
\textbf{Ours (Growing)}
& \textbf{80.33}
& \textbf{87.36}
& \textbf{86.43}
& \textbf{90.62} \\
\bottomrule
\end{tabular}
\caption{Backend-averaged VKC and VBS results on the expanded benchmark (\%). Each value is computed from the three backend-specific means. Independent baselines, matched controls, and historical repository settings are separated.}
\label{tab:backend_averaged_results}
\end{table*}

The frozen-history framework achieves the highest VKC and VBS among the controlled independent comparisons under both call budgets.

With five calls, it also exceeds the performance of all independent baselines and matched controls operating with ten calls. This result highlights the value of organizing verification decisions under limited model interactions.

\subsubsection{Backend-averaged Ablation Results.}

Table~\ref{tab:backend_averaged_ablation} summarizes the stage-level ablation results on the expanded benchmark.

\begin{table}[t]
\centering
\small
\begin{tabular}{@{}lcccc@{}}
\toprule
\multirow{2}{*}{\textbf{Variant}}
& \multicolumn{2}{c}{$K=5$}
& \multicolumn{2}{c}{$K=10$} \\
\cmidrule(lr){2-3}
\cmidrule(lr){4-5}
& VKC & VBS
& VKC & VBS \\
\midrule
Variant 1
& 53.66 & 61.44 & 62.17 & 69.67 \\
Variant 2
& 41.22 & 44.22 & 48.66 & 56.17 \\
Variant 3
& 53.78 & 63.22 & 64.00 & 70.11 \\
\midrule
\textbf{Full}
& \textbf{76.42}
& \textbf{83.43}
& \textbf{78.25}
& \textbf{88.11} \\
\bottomrule
\end{tabular}
\caption{Backend-averaged stage-level ablation results on the expanded benchmark (\%).}
\label{tab:backend_averaged_ablation}
\end{table}

Removing Hierarchical Circuit Grounding reduces backend-averaged VKC by approximately $22.76$ and $16.08$ percentage points under five and ten calls, respectively.

Removing MDP-formulated TB Generation produces the largest degradation, with coverage decreasing to $41.22\%$ and $48.66\%$ under the two budgets.

Removing Trajectory-guided Self-evolution reduces VKC by approximately $22.65$ and $14.25$ percentage points, respectively.

The larger reductions associated with removing circuit grounding and historical experience under the smaller call budget highlight their contribution to budget-constrained exploration. The degradation associated with removing MDP-formulated generation demonstrates the importance of structured revision and accumulated verification evidence throughout the search.

\subsubsection{Effect of Experience Accumulation.}

Table~\ref{tab:experience_accumulation_gains} reports the performance changes obtained by growing the historical repository during sequential target evaluation.

\begin{table}[t]
\centering
\small
\begin{tabular}{@{}lcccc@{}}
\toprule
\multirow{2}{*}{\textbf{Backend}}
& \multicolumn{2}{c}{$K=5$}
& \multicolumn{2}{c}{$K=10$} \\
\cmidrule(lr){2-3}
\cmidrule(lr){4-5}
& $\Delta$VKC & $\Delta$VBS
& $\Delta$VKC & $\Delta$VBS \\
\midrule
Qwen
& $+3.90$ & $+3.37$
& $+8.25$ & $+1.66$ \\
GPT
& $+5.12$ & $+2.47$
& $+7.96$ & $+1.44$ \\
Gemini
& $+2.71$ & $+5.95$
& $+8.34$ & $+4.44$ \\
\midrule
\textbf{Average}
& $\mathbf{+3.91}$ & $\mathbf{+3.93}$
& $\mathbf{+8.18}$ & $\mathbf{+2.51}$ \\
\bottomrule
\end{tabular}
\caption{Performance gains from growing history relative to frozen history, measured in percentage points.}
\label{tab:experience_accumulation_gains}
\end{table}

Experience accumulation improves both VKC and VBS across all three LLM backends and both interaction budgets.

The average coverage gain is $3.91$ percentage points under five calls and $8.18$ percentage points under ten calls. The larger gain under the ten-call budget indicates that additional revision opportunities can complement the use of accumulated historical experience.

The consistent improvements across backends support the use of simulator-grounded trajectories as reusable verification decision knowledge.

\subsubsection{Supplementary Validity Results on the Original Benchmark.}

The original evaluation contains 24 target circuits spanning LDO, BGR, and OPAMP.

Table~\ref{tab:ablation_results_all} presents the original stage-level ablation results, including SE0, SE1, SE2, VKC, and VBS under Single Run, Best@5, and Avg@5.

These experiments use the original benchmark and its evaluation protocol, including the original category-specific eligible additional KPI sets. They are reported separately from the expanded 32-circuit experiments.

\begin{table*}[t]
\centering
\footnotesize
\setlength{\tabcolsep}{2pt}
\begin{tabular}{@{}lccccccccccccccc@{}}
\toprule
\multirow{2}{*}{\textbf{Variant}}
& \multicolumn{5}{c}{\textbf{Qwen}}
& \multicolumn{5}{c}{\textbf{GPT}}
& \multicolumn{5}{c}{\textbf{Gemini}} \\
\cmidrule(lr){2-6}
\cmidrule(lr){7-11}
\cmidrule(lr){12-16}
& SE0 & SE1 & SE2 & VKC & VBS
& SE0 & SE1 & SE2 & VKC & VBS
& SE0 & SE1 & SE2 & VKC & VBS \\
\midrule

\multicolumn{16}{@{}l}{\textit{Single Run}} \\

Full
& 100.00 & 95.83 & 91.67 & 68.96 & 77.08
& 100.00 & 100.00 & 91.67 & 72.50 & 80.83
& 100.00 & 87.50 & 83.33 & 67.29 & 75.21 \\

Var. 1
& 95.83 & 83.33 & 79.17 & 58.13 & 65.62
& 95.83 & 91.67 & 83.33 & 61.88 & 69.17
& 91.67 & 83.33 & 75.00 & 56.25 & 63.96 \\

Var. 2
& 83.33 & 75.00 & 66.67 & 41.25 & 51.46
& 87.50 & 83.33 & 79.17 & 44.79 & 55.00
& 79.17 & 79.17 & 66.67 & 37.71 & 47.71 \\

Var. 3
& 100.00 & 91.67 & 83.33 & 62.71 & 70.83
& 100.00 & 95.83 & 87.50 & 66.25 & 74.38
& 95.83 & 87.50 & 79.17 & 60.83 & 68.96 \\

\midrule

\multicolumn{16}{@{}l}{\textit{Best@5}} \\

Full
& 100.00 & 100.00 & 100.00 & 81.46 & 88.54
& 100.00 & 100.00 & 100.00 & 85.21 & 91.25
& 100.00 & 100.00 & 100.00 & 79.58 & 86.88 \\

Var. 1
& 100.00 & 95.83 & 91.67 & 70.83 & 76.67
& 100.00 & 100.00 & 87.50 & 74.38 & 80.21
& 100.00 & 95.83 & 83.33 & 67.92 & 73.96 \\

Var. 2
& 87.50 & 83.33 & 79.17 & 46.88 & 56.46
& 95.83 & 91.67 & 83.33 & 51.46 & 61.04
& 91.67 & 83.33 & 79.17 & 43.12 & 52.92 \\

Var. 3
& 100.00 & 100.00 & 95.83 & 75.21 & 82.08
& 100.00 & 100.00 & 91.67 & 78.75 & 85.83
& 100.00 & 100.00 & 91.67 & 75.21 & 80.21 \\

\midrule

\multicolumn{16}{@{}l}{\textit{Avg@5}} \\

Full
& 100.00 & 87.50 & 85.83 & 75.21 & 82.81
& 100.00 & 95.00 & 90.83 & 79.04 & 86.04
& 100.00 & 88.33 & 85.00 & 73.62 & 81.04 \\

Var. 1
& 96.67 & 84.17 & 80.83 & 63.62 & 69.85
& 95.00 & 86.67 & 81.67 & 67.21 & 73.81
& 95.00 & 81.67 & 77.50 & 60.92 & 67.98 \\

Var. 2
& 82.50 & 78.33 & 70.00 & 42.62 & 52.33
& 88.33 & 84.17 & 77.50 & 46.58 & 56.40
& 81.67 & 75.83 & 70.83 & 38.79 & 48.69 \\

Var. 3
& 100.00 & 86.67 & 83.33 & 68.21 & 75.58
& 100.00 & 90.83 & 84.17 & 71.58 & 79.23
& 97.50 & 84.17 & 78.33 & 67.29 & 73.71 \\

\bottomrule
\end{tabular}
\caption{Complete original ablation results on 24 target circuits under five LLM calls (\%). Single Run, Best@5, and Avg@5 follow the original reporting protocol. These results provide supplementary validity evidence and are reported separately from the expanded-benchmark experiments.}
\label{tab:ablation_results_all}
\end{table*}

Under Avg@5, the full framework achieves backend-averaged SE2, VKC, and VBS of $87.22\%$, $75.96\%$, and $83.30\%$, respectively.

Removing Hierarchical Circuit Grounding reduces both physical validity and verified KPI coverage. Removing MDP-formulated generation causes the largest coverage degradation, while removing historical decision reuse also reduces verification performance.

Under Best@5, the full framework reaches $100\%$ on SE0, SE1, and SE2 across all three backends.

These results complement the expanded-benchmark experiments by illustrating the relationship between simulation validity and verified KPI completion under the original repeated-trial protocol.

\subsubsection{Representative Failure Mechanisms.}

The structured evaluation process distinguishes several failure mechanisms in analog TB generation.

\textbf{Execution failures.}
Invalid simulator syntax, incorrect DUT instantiation, unresolved circuit references, and unsuccessful simulation execution prevent a TB from satisfying SE0.

\textbf{Numerical failures.}
Missing measurement crossings, undefined expressions, failed measurement statements, and non-finite outputs prevent a TB from satisfying SE1.

\textbf{Physical validity failures.}
A TB may execute and return numerical measurements while exercising inappropriate operating conditions or producing physically inconsistent results. Such behavior is assessed through SE2 and the KPI-specific verification conditions.

\textbf{Incomplete verification.}
A valid TB may omit required analyses or measurements. These omissions reduce VKC even when the joint validity gate is satisfied.

\textbf{Transfer incompatibility.}
A retrieved historical strategy may require interface roles, excitation conditions, loading configurations, or measurement prerequisites that are unavailable in the target circuit. Safety-gated adaptation restricts or blocks the corresponding historical guidance.

These failure mechanisms motivate the joint organization of circuit semantics, sequential revision, accumulated verification evidence, and historical experience adaptation.

The expanded benchmark evaluates these mechanisms across diverse analog circuit functions and verification objectives, while the supplementary validity results characterize their effects on executable, numerical, and physical validity.

\end{document}